\documentclass{article}

\usepackage{microtype}
\usepackage{graphicx}
\usepackage{subcaption}
\usepackage{booktabs} 
\usepackage{placeins}

\usepackage{hyperref}

\usepackage[preprint]{icml2027}

\usepackage{amsmath}
\usepackage{amssymb}
\usepackage{mathtools}
\usepackage{amsthm}

\usepackage[capitalize,noabbrev]{cleveref}

\theoremstyle{plain}

\theoremstyle{definition}

\theoremstyle{remark}

\usepackage[textsize=tiny]{todonotes}

\icmltitlerunning{FaithKV: Faithful Heterogeneous KV-Cache Collaboration}

\begin{document}

\twocolumn[
  \icmltitle{FaithKV: Diagnosing and Mitigating Faithfulness Collapse in Heterogeneous KV-Cache Collaboration}



  \begin{icmlauthorlist}
  \icmlauthor{Ziming Dai}{cityu}
\end{icmlauthorlist}

\icmlaffiliation{cityu}{Department of Data Science,
City University of Hong Kong, Hong Kong SAR, China}

\icmlcorrespondingauthor{Ziming Dai}{phoenix.dai@my.cityu.edu.hk}

  \icmlkeywords{Large Language Models, KV Cache,
Heterogeneous Collaboration, Faithfulness,
Retrieval-Augmented Generation}

  \vskip 0.3in
]



\printAffiliationsAndNotice{}  

\begin{abstract}
Device-edge collaborative LLM inference under KV-only interfaces, where an on-device small language model shares precomputed key-value caches from long, noisy private histories with a stronger edge LLM while raw text remains local, has become an important paradigm for personalized assistants. Within this collaboration, directly transferring precomputed caches avoids redundant edge prefilling while keeping raw histories on-device. However, through disjoint-donor counterfactual tests and device-unique subset stratification, we reveal that existing cross-model KV baselines readily degenerate into content-insensitive soft prompts on noisy histories, a phenomenon we term faithfulness collapse, while device-edge KV collaboration also faces cross-hop retrieval blind spots and constrained wireless bandwidth. We propose \textbf{FaithKV}, a framework for frozen heterogeneous LLMs centered on restoring faithful, content-dependent KV collaboration. Asymmetric dual-view handshaking and bandwidth-adaptive sparse low-bit uploading deliver relevant cross-hop evidence within wireless budgets, while a manifold-locked anti-shortcut edge translator combining ridge warm-start, native-projection subspace locking, and donor-contrastive training promotes content-dependent reading of transferred states. Across two model families, three heterogeneous model pairs, and five benchmarks, FaithKV uses tens to a few hundred KiB of traffic to deliver the strongest counterfactual faithfulness $\Delta_d$ across all open-ended and multiple-choice benchmarks and substantial accuracy gains on multi-hop QA and long-term memory, while clarifying binary-prior and cross-family boundaries.
\end{abstract}

\section{Introduction}

Large language models are shifting from centralized cloud inference toward device-edge collaborative inference for personalized scenarios~\cite{narayan2025cost}. In personal intelligent assistants~\cite{gunter2024apple}, lightweight LLMs spanning 0.5B to 1B parameters run on mobile devices close to users, continuously caching personal histories such as chats, emails, and notes, whereas larger edge LLMs spanning 3B to 8B parameters handle complex reasoning and hold real-time or public context. When a query exceeds on-device capacity or requires supplementary edge information, efficiently coordinating local history with the edge LLM becomes critical to both accuracy and responsiveness.

Within this architecture, transferring key-value (KV) caches directly across models is emerging as a frontier paradigm for KV-only collaborative interfaces~\cite{fu2026cache,liu2026dual,rossi2026latent}. On one hand, when deployment interfaces expose precomputed on-device cache states rather than transmitting raw private text across endpoints, direct KV transfer avoids repeating full-sequence edge prefilling~\cite{yao2025cacheblend,lu2025turborag,liu2024cachegen} while keeping raw text local. On the other hand, practical device-edge ecosystems typically pair same-family models across scales with a shared vocabulary and frozen backbones. But mobile user histories are fragmented and mixed with substantial irrelevant noise. Compounded by tight on-device storage that precludes heavy standalone retrieval models and constrained wireless bandwidth, transmitting effective KV states across frozen heterogeneous models at low bandwidth and high fidelity remains challenging.

Existing paradigms fall short under these constraints. Text-to-text summarization (T2T)~\cite{xu2024recomp} incurs heavy on-device autoregressive decoding overhead and misses cross-hop entities or hallucinates without edge context. Full-layer KV mapping such as C2C~\cite{fu2026cache} transmits dense states far beyond wireless budgets and struggles with asymmetric context splits. Single-model KV pruning~\cite{zhang2023h2o,li2024snapkv,liu2026chunkkv,zhang2026litekv} cannot translate across heterogeneous architectures. While fixed-slot pooling methods~\cite{liu2026dual,rossi2026latent} minimize traffic, our counterfactual evaluation via disjoint-donor replacement and device-unique subset stratification exposes widespread faithfulness collapse: \textit{on noisy histories, they degenerate into content-insensitive soft prompts that perturb the edge cache rather than reading on-device evidence.}

As diagnosed in Section~\ref{sec2}, achieving bandwidth-efficient and content-faithful heterogeneous KV collaboration triggers three challenges along the pipeline. \textbf{(C1) Cross-hop evidence omission during local on-device retrieval.} Without an external retriever, local attention cannot see the edge bridging context $A$ and misses critical cross-hop chunks. \textbf{(C2) Cache compression distortion under bandwidth-constrained transmission.} Uploading full-layer states exceeds wireless budgets, while per-token low-bit quantization is degraded by persistent channel-wise key outliers~\cite{liu2024kivi}. \textbf{(C3) Faithfulness collapse in frozen heterogeneous translation.} Under frozen backbones, translators lacking geometric constraints and anti-shortcut supervision still ignore on-device inputs in favor of edge priors.

To address these challenges, we propose \textbf{FaithKV}, a single-round-trip, retriever-free framework pairing dual-view handshaking and adaptive sparse INT4 uploading with a manifold-locked, donor-contrastive translator.

Our main contributions are as follows:
\begin{itemize}
    \item We formalize disjoint-donor replacement and device-unique subset stratification, diagnosing cross-hop omission, cache compression distortion, and faithfulness collapse in noisy asymmetric KV collaboration.
    \item We propose \textbf{FaithKV}, combining lightweight dual-view handshaking, per-channel INT4 anchor layer uploading, and edge translation with ridge initialization and frozen native projections.
    \item Across two model families, three cross-architecture pairs, and five benchmarks, FaithKV delivers the strongest counterfactual faithfulness $\Delta_d$ across open-ended and multiple-choice tasks at tens to a few hundred KiB, while revealing a divergence between numerical KV reconstruction fidelity and downstream functional faithfulness.
\end{itemize}

\section{Problem Formulation and Observations}\label{sec2}

\subsection{Problem Formulation and Faithfulness Metrics}

\textbf{Asymmetric Device-Edge Setting.} Consider collaborative inference between a frozen on-device LLM $\mathcal{M}_D$ with $L_D$ layers, hidden dimension $d_D$, and $H_D$ KV heads, and a frozen same-family edge LLM $\mathcal{M}_E$ with $L_E$ layers, hidden dimension $d_E \gg d_D$, and $H_E$ KV heads sharing a vocabulary. The device holds a noisy private history $B = \{c_1, \dots, c_K\}$ of $K$ contiguous semantic chunks and its precomputed cache $\mathcal{C}_D(B)$, while the edge holds supplementary context $A$ and query $Q$ under a KV-only collaborative interface where raw text $B$ is withheld from uplink. Without an external on-device retriever, single-round-trip collaboration exchanges a downlink message $m_{\downarrow}$ and a device uplink payload $m_{\uparrow}$ derived from $\mathcal{C}_D(B)$. The edge then translates $m_{\uparrow}$ into $\widehat{\mathcal{C}}_E$ and predicts answer $Y$ alongside $\mathcal{C}_E(A)$. With trainable parameters $\Theta$, byte length $\vert\cdot\vert$, and bidirectional budget $\mathcal{B}$, we optimize:
\begin{equation}
\begin{aligned}
\min_{\Theta} \quad  \mathbb{E}_{(A,B,Q,Y)}&\!\Big[\mathcal{L}\big(\mathcal{M}_E(Y \mid \mathcal{C}_E(A), \widehat{\mathcal{C}}_E, Q)\big)\Big], \\
\text{s.t.} &\quad  \vert m_{\downarrow}\vert + \vert m_{\uparrow}\vert \le \mathcal{B},
\end{aligned}
\end{equation}
where $\mathbb{E}[\cdot]$ is over data quadruples $(A,B,Q,Y) \sim \mathcal{D}$ and $\mathcal{L}(\cdot)$ is the answer negative log-likelihood loss.

\textbf{Counterfactual Faithfulness Metrics.} Since aggregate scores cannot separate true factual transfer from soft-prompt shortcuts, we introduce two diagnostics. First, the disjoint-donor net gain $\Delta_d = S(A_i, B_i, Q_i) - S(A_i, B_j, Q_i)$ replaces the $i$-th device cache with an unrelated history $B_j$ whose ground-truth answers are disjoint from $Y_i$, meaning $j \neq i$ and $Y_j \cap Y_i = \emptyset$, under identical edge inputs and budget, where $S(\cdot)$ is the task metric. Second, subset stratification partitions examples by answer provenance in the raw text into edge-supported $\mathcal{D}_A$, where the answer appears in $A$, and device-unique $\mathcal{D}_B$, where it appears only in $B$.

\subsection{Observations}
\begin{figure}[t]
  \centering
  \includegraphics[width=0.49\columnwidth]{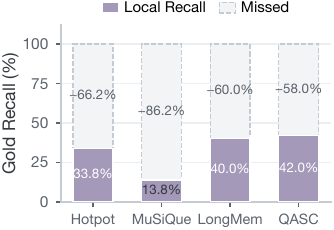}\hfill
  \includegraphics[width=0.49\columnwidth]{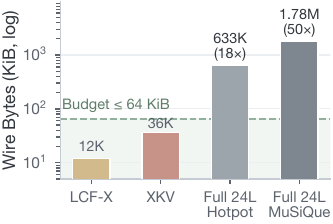}
  \vspace{-4pt}
  \caption{Empirical diagnosis of on-device retrieval blind spots and wireless KV transmission overhead on Qwen2.5-0.5B $\to$ 3B. \textbf{Left:} gold evidence chunk recall under device-only local attention selection across four benchmarks. \textbf{Right:} bidirectional wire bytes on a log scale comparing fixed-slot pooling against full 24-layer BF16 KV transmission.}
  \label{fig:obs12}
  \vspace{-4pt}
\end{figure}

\paragraph{Obs.~1: Cross-hop blind spot in local selection.} Without an external retriever, filtering $B$ solely via local attention achieves only 33.8\%, 13.8\%, 40.0\%, and 42.0\% chunk recall on HotpotQA, MuSiQue, LongMemEval, and QASC in the left panel of Figure~\ref{fig:obs12}, missing 58.0\% to 86.2\% of gold evidence. Because the device cannot see edge context $A$, it fails to locate cross-hop entities from $Q$ alone, motivating an ultra-lightweight edge guidance signal matched directly over cached KV states to address \textbf{C1}.

\paragraph{Obs.~2: Wireless bandwidth wall and channel outliers.} Even with accurate selection, uploading full-layer BF16 KV in Qwen2.5-0.5B requires 12,288~B/token, averaging 632.9~KiB on HotpotQA and 1,783.7~KiB on MuSiQue, which is $17.6\times$ to $49.5\times$ the 36.0~KiB volume of XKV, while full-layer C2C reaches tens of MiB on Qwen3-8B in the right panel of Figure~\ref{fig:obs12}. Moreover, persistent channel-wise key outliers~\cite{liu2024kivi} inflate per-token quantization scales and degrade normal channels, motivating sparse anchor layers, per-channel low-bit encoding, and bandwidth-aware truncation to address \textbf{C2}.

\begin{figure}[t]
  \centering
  \includegraphics[width=0.49\columnwidth]{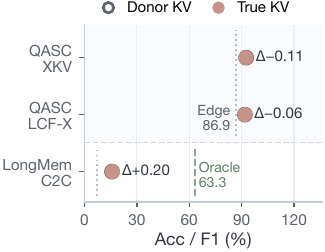}\hfill
  \includegraphics[width=0.49\columnwidth]{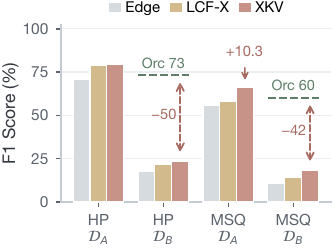}
  \vspace{-4pt}
  \caption{Empirical diagnosis of faithfulness collapse in fixed-slot pooled KV collaboration. \textbf{Left:} comparison between true device KV and disjoint-donor KV replacement on QASC and LongMemEval. \textbf{Right:} subset stratification on HotpotQA and MuSiQue comparing performance on $\mathcal{D}_A$ versus $\mathcal{D}_B$ against the plaintext oracle.}
  \label{fig:obs3}
  \vspace{-4pt}
\end{figure}

\paragraph{Obs.~3: Faithfulness collapse in pooled and unconstrained KV collaboration.} Under the unified Qwen2.5-0.5B $\to$ 3B protocol, XKV and LCF-X compress traffic to 12 to 36~KiB via fixed-slot pooling, yet swapping in a disjoint donor on QASC shifts accuracy only from 92.49\% and 91.79\% to 92.60\% and 91.85\%, with 0.27\% prediction flips and $\Delta_d$ of $-0.11\%$ and $-0.06\%$ in the left panel of Figure~\ref{fig:obs3}. Similarly, full-layer C2C-Adapt on LongMemEval retains 15.82~F1 under a wrong donor versus 16.02 with true KV, yielding $\Delta_d = +0.20$. The right panel of Figure~\ref{fig:obs3} shows that on MuSiQue, XKV inflates $\mathcal{D}_A$ by $+10.3$~F1 over Edge-Only while trailing Oracle-Text on $\mathcal{D}_B$ by 42.34~F1 on MuSiQue and 49.96~F1 on HotpotQA, indicating that global pooling acts like a soft prompt perturbing $\mathcal{C}_E(A)$ and motivating whole-chunk subspace-locked, zero-tampering translation for \textbf{C3}.

\section{Methodology}
\begin{figure*}[t]
  \centering
  \includegraphics[width=\textwidth]{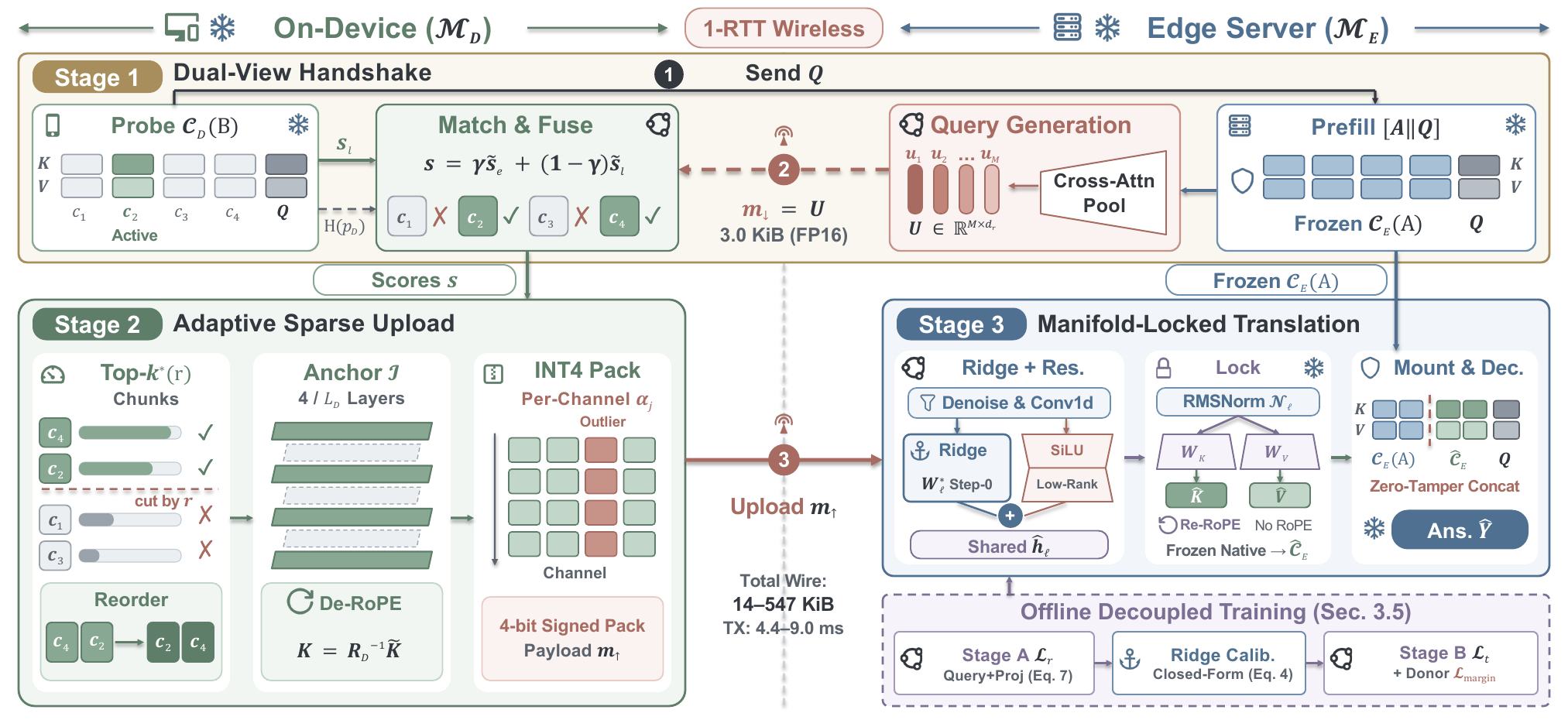}
  \vspace{-4pt}
  \caption{Overview of \textbf{FaithKV}. The framework integrates dual-view semantic handshaking, bandwidth-adaptive sparse INT4 uploading, and manifold-locked edge translation within a single device-edge communication round trip.}
  \label{fig:overview}
  \vspace{-6pt}
\end{figure*}

\subsection{Architecture Overview}
With both backbones strictly frozen, FaithKV executes three stages within a single communication round trip aligned with Challenges~1 to 3 in Figure~\ref{fig:overview}, namely dual-view handshaking in Section~\ref{sec:stage1}, adaptive sparse INT4 anchor-layer uploading over $\mathcal{I} \subset \{1,\dots,L_D\}$ in Section~\ref{sec:stage2}, and edge-side manifold-locked translation with zero-tampering mounting in Section~\ref{sec:stage3}, trained offline via decoupled stages in Section~\ref{sec:train}.

\subsection{Debiased Probing and Dual-View Handshaking}\label{sec:stage1}
Appending $Q$ to $\mathcal{C}_D(B)$ for one forward step, the device computes the Shannon entropy $H(p_D) = -\sum_{v \in \mathcal{V}} p_D(v)\log p_D(v)$ of the first-answer distribution $p_D$ over vocabulary $\mathcal{V}$, where $p_D(v)$ is the probability of token $v$. Optional entropy routing answers low-entropy queries locally at zero bandwidth, while high-entropy queries pass $H(p_D)$ to Stage~2. In parallel, the device extracts query-to-history attention at anchor layers $\mathcal{I}$, clips initial attention-sink peaks~\cite{xiao2024efficient}, masks template tokens, and aggregates top responses per chunk $c_k$ into normalized local scores $s_l(c_k)$.

Concurrently, the edge reuses hidden states from its standard forward pass of $\mathcal{M}_E$ over $[A \,\Vert\, Q]$ and applies lightweight cross-attention pooling to produce a query matrix $U \in \mathbb{R}^{M \times d_r}$ whose rows are $M$ unit-norm views $u_1, \dots, u_M \in \mathbb{R}^{d_r}$ in shared retrieval dimension $d_r$, sent as downlink $m_{\downarrow}$. Without an external retriever, a lightweight device projector maps position-decoupled anchor KV states from Section~\ref{sec:stage2} into unit-norm token keys $z_t \in \mathbb{R}^{d_r}$. Inspired by late interaction~\cite{khattab2020colbert}, we compute token max-view similarity $a_t = \max_{1 \le m \le M} u_m^\top z_t$ and form chunk edge-view scores $s_e(c_k)$ via fixed weighted aggregation of the chunk maximum, top-token mean, and chunk mean.

\subsection{Bandwidth-Adaptive Selection and Sparse Uploading}\label{sec:stage2}
Since higher uncertainty $H(p_D)$ signals greater need for edge context $A$, a monotonic Sigmoid gate $\gamma(H(p_D)) \in [\gamma_0, \gamma_1]$ with lower and upper bounds $\gamma_0$ and $\gamma_1$ fuses standardized scores $\tilde{s}_e(c_k), \tilde{s}_l(c_k)$ into $s(c_k) = \gamma(H(p_D))\tilde{s}_e(c_k) + (1 - \gamma(H(p_D)))\tilde{s}_l(c_k)$. Sorting chunks by $s(c_k)$ into $s$, we choose upload count $k^*$ at inference without retraining:
\begin{equation}
    k^* = \arg\max_{k:\, \vert m_{\downarrow}\vert + \vert m_{\uparrow}(k)\vert \le \mathcal{B}} \left( \sum_{j=1}^{k} \pi_j(s / \tau) - \eta\, T(k, r) \right),
\end{equation}
where $\pi_j(\cdot)$ is the $j$-th Softmax probability, $\tau$ is temperature, $\eta$ is latency penalty, and $T(k, r)$ is transmission latency of packed top-$k$ chunks under bandwidth $r$. Selected chunks retain chronological order to preserve causality.

For selected chunks, the device applies the exact RoPE inverse~\cite{su2024roformer} $K_{D,\ell,p} = R_D(p)^{-1}\tilde{K}_{D,\ell,p}$ to cached keys $\tilde{K}_{D,\ell,p}$ at layer $\ell$ and position $p$, then extracts anchor layers $\mathcal{I}$. To resist key channel outliers~\cite{liu2024kivi}, for anchor entries $X_{t,j}$ at token $t$ and channel $j$, we compute per-channel symmetric scales $\alpha_j = \max_t \vert X_{t,j}\vert / (2^{b-1}-1)$ at bit-width $b$, quantize $X_{t,j}/\alpha_j$ into $b$-bit integers $q_{t,j}$, packed into $m_{\uparrow}$.

\subsection{Manifold-Locked Translation and Mounting}\label{sec:stage3}
After unpacking $m_{\uparrow}$, for each edge layer $\ell \in \{1,\dots,L_E\}$, the edge concatenates the depth-aligned local anchor-layer window and standardizes it into source feature $x_\ell$. A low-rank gate $g_\ell$ suppresses noisy channels, followed by an identity-initialized local 1D convolution $\psi_\ell(\cdot)$ strictly bounded within each chunk:
\begin{equation}
    g_\ell = 2\sigma\big((x_\ell W_{1,\ell}) W_{2,\ell}\big), \quad \tilde{x}_\ell = \psi_\ell(x_\ell \odot g_\ell),
\end{equation}
where $\sigma(\cdot)$ is Sigmoid, $W_{1,\ell}, W_{2,\ell}$ are gate projections, $\odot$ is element-wise multiplication, and $\tilde{x}_\ell$ is the denoised feature.

To prevent frozen-backbone translators from collapsing to shortcuts at initialization, we extract standardized zero-mean, unit-variance simulated-quantized source features $\tilde{X}_\ell$ and true edge plaintext input hidden states $H_\ell$ with mean $\bar{H}_\ell$ on a small aligned calibration set, solving layer-wise centered ridge regression:
\begin{equation}
    W_{\ell}^* = \arg\min_W \big\Vert \tilde{X}_\ell W - (H_\ell - \bar{H}_\ell)\big\Vert_F^2 + \lambda_0 \Vert W\Vert_F^2,
\end{equation}
with Frobenius norm $\Vert\cdot\Vert_F$, regularization $\lambda_0$, and optimal bias $b_\ell^* = \bar{H}_\ell$, which is exact at step zero because $g_\ell$ initializes to unity and $\psi_\ell$ initializes to identity on standardized inputs. Initializing $(W_\ell, b_\ell)$ with $(W_\ell^*, b_\ell^*)$, we add a zero-initialized low-rank residual to predict $\hat{h}_\ell$:
\begin{equation}
    \hat{h}_\ell = \tilde{x}_\ell W_\ell + b_\ell + \phi(\tilde{x}_\ell W_{a,\ell} + b_{a,\ell}) W_{u,\ell},
\end{equation}
where $\phi(\cdot)$ is SiLU, $W_{a,\ell}, b_{a,\ell}$ are down-projection parameters, and $W_{u,\ell}$ is the zero-initialized up-projection, anchoring training in the true edge hidden basin from step zero.

Rather than freely regressing KV states, we route $\hat{h}_\ell$ through the frozen native edge normalization and KV projections:
\begin{equation}
    \hat{K}_{E,\ell} = \mathcal{N}_{K,\ell}\big(\mathcal{N}_\ell(\hat{h}_\ell) W_{K,\ell}\big), \quad \hat{V}_{E,\ell} = \mathcal{N}_\ell(\hat{h}_\ell) W_{V,\ell},
\end{equation}
where $\mathcal{N}_\ell(\cdot)$ is frozen RMSNorm, $W_{K,\ell}, W_{V,\ell}$ represent the full frozen native KV linear layers including additive QKV bias when present on Qwen2.5, and $\mathcal{N}_{K,\ell}(\cdot)$ applies native QK-Norm when present and the identity map otherwise, yielding pre-rotation key $\hat{K}_{E,\ell}$ and value $\hat{V}_{E,\ell}$ anchored to the native projection manifold and normalization scale at zero extra parameters. Given edge context length $N_E$ covering positions $[0, N_E-1]$, the edge applies contiguous RoPE $R_E(N_E + t)$~\cite{su2024roformer} at chunk token offset $t$ to $\hat{K}_{E,\ell}$ and mounts $\mathcal{C}_E^+ = [\mathcal{C}_E(A) \,\Vert\, \widehat{\mathcal{C}}_E]$ without modifying $\mathcal{C}_E(A)$ before decoding $Q$.

\subsection{Offline Two-Stage Training Objectives}\label{sec:train}
With both backbones frozen, we decouple offline training into two stages. \textbf{Stage~A} jointly trains the edge query generator and device projector using:
\begin{equation}
    \mathcal{L}_r = \mathcal{L}_w + \lambda_b \mathcal{L}_b + \lambda_o \big\Vert U U^\top - I_M\big\Vert_F^2,
\end{equation}
combining intra-history multi-positive contrastive loss $\mathcal{L}_w$, in-batch bidirectional contrastive loss $\mathcal{L}_b$, and query orthogonality regularization, where $I_M$ is the $M \times M$ identity matrix and $\lambda_b, \lambda_o$ are loss weights. \textbf{Stage~B} fine-tunes the ridge-initialized translator with random distractor chunks and simulated $b$-bit per-channel quantization:
\begin{equation}
\begin{aligned}
    \mathcal{L}_t &= \mathcal{L}_c + \lambda_k \mathcal{L}_k(p^* \,\Vert\, p_E) + \lambda_m \mathcal{L}_m(\hat{h}^+, h^*) \\
    &\quad + \lambda_d \max\!\big(0, \delta + \mathcal{L}_c - \mathcal{L}_d\big),
\end{aligned}
\end{equation}
where $\mathcal{L}_c$ is answer cross-entropy, $\mathcal{L}_k$ is KL distillation from edge plaintext teacher $p^*$ to prediction $p_E$, $\mathcal{L}_m$ aligns positive hidden states $\hat{h}^+$ to teacher states $h^*$, and the donor-margin term $\mathcal{L}_{\mathrm{margin}} = \max(0, \delta + \mathcal{L}_c - \mathcal{L}_d)$ with threshold $\delta$ and weights $\lambda_k, \lambda_m, \lambda_d$ penalizes shortcuts using disjoint-donor cross-entropy $\mathcal{L}_d$. Checkpoints are selected lexicographically by primary metric and $\Delta_d$, and all defaults remain unified across benchmarks and both model families except scaling down $\delta$ for single-bit binary tasks as listed in Appendix~\ref{app:setup}.

\section{Experiments}

\subsection{Experimental Setup}

\paragraph{Benchmarks and Model Pairs.}
We evaluate FaithKV on five asymmetric device-edge private collaboration benchmarks spanning multi-hop QA, scientific multiple-choice, binary reasoning, and long-horizon conversational memory, namely HotpotQA~\cite{yang2018hotpotqa}, MuSiQue~\cite{trivedi2022musique}, QASC~\cite{khot2020qasc}, StrategyQA~\cite{geva2021did}, and LongMemEval~\cite{wu2024longmemeval}, with dataset sizes and split details in Appendix~\ref{app:setup}. Our models span two families and three cross-architecture heterogeneous pairs with all backbone weights strictly frozen. These pairs are Qwen2.5-0.5B-Instruct $\to$ Qwen2.5-3B-Instruct at $6\times$ scale using GQA with QKV bias~\cite{qwen2.5}, Qwen3-0.6B $\to$ Qwen3-8B at $13.3\times$ scale in non-thinking mode with QK-Norm~\cite{qwen3technicalreport}, and Llama-3.2-1B-Instruct $\to$ Llama-3.2-3B-Instruct at $3\times$ scale using scaled RoPE without QKV bias or QK-Norm~\cite{grattafiori2024llama}, detailed in Table~\ref{tab:app_models}.

\paragraph{Baselines, Metrics, and Defaults.}
We compare against four baseline families. First, text-to-text summarization collaboration includes blind on-device summarization T2T-Blind and query-guided summarization T2T-Q-Guided. Second, fixed-slot pooled KV communication includes three-slot pooling XKV~\cite{liu2026dual} and two-level pooling LCF-X~\cite{rossi2026latent}. Third, full-layer KV mapping uses an asymmetric adaptation of Cache-to-Cache, denoted C2C-Adapt and detailed in Appendix~\ref{app:baselines}~\cite{fu2026cache}. Fourth, reference bounds include edge-only inference Edge-Only, oracle chunk selection with 4-layer INT4 translation Oracle-KV, and the plaintext ceiling Oracle-Text. We report overall F1 or accuracy, device-unique subset performance on $\mathcal{D}_B$, disjoint-donor net gain $\Delta_d$, donor-swap prediction flip rate \texttt{Chg\%}, and bidirectional wire bytes verified via actual bit-packing. For FaithKV, we report our fully deployable, zero-oracle online method \textbf{FaithKV} with per-query bandwidth-adaptive chunk selection at nominal 100~Mbps. We also include a semi-oracle reference \texttt{FaithKV (Oracle-k)} that uses the ground-truth support chunk count $k$ from dataset annotations, which is unavailable at test time, to isolate chunk-count estimation error from retrieval and translation. By default, we set $M=6$, $d_r=256$, $|\mathcal{I}|=4$ uniform anchor layers, and $b=4$-bit per-channel symmetric quantization, with the full hyperparameter and footprint ledger in Table~\ref{tab:app_hparams}.

\subsection{Main Results across Five Benchmarks}\label{sec:exp_main}

\begin{table*}[t]
\caption{Main results on Qwen2.5-0.5B-Instruct $\to$ 3B-Instruct under 100\% offloading at 100~Mbps, reporting Overall / $\mathcal{D}_B$ F1 or Acc\% and wire KiB. $^*$Plaintext summary bytes requiring 0.23--1.42~s device decoding, and $^\dagger$soft-prompt shortcuts with near-zero $\Delta_d$.}
\label{tab:main_q25}
\vspace{-4pt}
\vskip 0.08in
\centering
\small
\setlength{\tabcolsep}{3.5pt}
\resizebox{\textwidth}{!}{%
\begin{tabular}{llccccc}
\toprule
Method & Category & HotpotQA (KiB) & MuSiQue (KiB) & QASC (KiB) & StrategyQA (KiB) & LongMemEval (KiB) \\
\midrule
Edge-Only & Lower Bound & 51.13 / 17.59 (0) & 34.17 / 10.63 (0) & 86.93 / 79.13 (0) & 69.21 / 96.09 (0) & 7.29 / 3.07 (0) \\
T2T-Blind & Text-to-Text & 44.58 / 17.89 (0.4$^*$) & 26.87 / 12.92 (0.4$^*$) & 86.29 / 80.33 (0.4$^*$) & 65.28 / 98.32 (0.4$^*$) & 4.36 / 2.89 (0.4$^*$) \\
T2T-Q-Guided & Text-to-Text & 39.22 / 28.14 (0.2$^*$) & 19.55 / 14.92 (0.2$^*$) & 71.33 / 69.22 (0.4$^*$) & 59.39 / 97.77 (0.1$^*$) & 11.17 / 12.02 (0.4$^*$) \\
LCF-X & KV Pooling & 57.36 / 21.78 (12.0) & 36.92 / 14.16 (12.0) & 91.79 / 85.29 (12.0) & \textbf{78.38}$^\dagger$ / 69.83 (12.0) & 8.65 / 10.09 (12.0) \\
XKV & KV Pooling & 58.46 / 23.25 (36.0) & \textbf{43.06}$^\dagger$ / 17.94 (36.0) & 92.49 / 84.53 (36.0) & \textbf{78.38}$^\dagger$ / 77.65 (36.0) & 11.67 / 13.07 (36.0) \\
C2C-Adapt & Full-Layer KV & 55.98 / 18.99 (6,137) & 42.38 / 20.01 (6,144) & 91.25 / 83.93 (2,473) & 71.62 / 73.74 (3,299) & 16.02 / 12.02 (6,144) \\
\midrule
\textbf{FaithKV} & \textbf{Ours} & \textbf{61.55 / 39.36} (53.7) & 42.69 / \textbf{23.14} (60.2) & \textbf{95.52 / 91.89} (14.1) & 75.33 / \textbf{92.74} (20.8) & \textbf{21.11 / 23.47} (94.1) \\
\midrule
\textit{FaithKV (Oracle-k)} & \textit{Semi-Oracle} & \textit{61.46 / 38.34 (31.9)} & \textit{42.76 / 22.88 (80.3)} & \textit{95.46 / 92.19 (10.9)} & \textit{76.20 / 93.85 (15.6)} & \textit{22.97 / 26.58 (64.2)} \\
\textit{Oracle-KV} & \textit{Upper Bound} & \textit{68.72 / 53.01 (28.6)} & \textit{50.43 / 37.86 (73.7)} & \textit{95.84 / 92.79 (7.8)} & \textit{76.20 / 93.85 (12.3)} & \textit{27.87 / 33.95 (56.1)} \\
\textit{Oracle-Text} & \textit{Ceiling} & \textit{75.18 / 73.21 (Text)} & \textit{58.77 / 60.28 (Text)} & \textit{95.79 / 94.74 (Text)} & \textit{77.29 / 97.21 (Text)} & \textit{63.25 / 86.57 (Text)} \\
\bottomrule
\end{tabular}%
}
\vspace{-6pt}
\end{table*}

Table~\ref{tab:main_q25} summarizes main results on Qwen2.5-0.5B $\to$ 3B, with full EM, chunk recall, and optional local routing in Table~\ref{tab:app_q25}, and 2,000-resample question-clustered Paired Bootstrap CIs in Table~\ref{tab:app_boot}. On open-domain multi-hop QA and long-horizon memory, where on-device factual transfer is most demanding, FaithKV delivers substantial gains. On HotpotQA, our online FaithKV reaches 61.55 Overall and 39.36 $\mathcal{D}_B$ F1 with $p<5\times 10^{-4}$, surpassing XKV by $+16.11$ $\mathcal{D}_B$ F1 and even outperforming the semi-oracle Oracle-k reference at 61.46 and 38.34. On LongMemEval, FaithKV achieves $1.8\times$ to $2.4\times$ the F1 of XKV and LCF-X, rising further to 26.11 and 31.37 with Stage-1 local routing as analyzed in Section~\ref{sec:exp_sys}. On MuSiQue, although XKV edges slightly higher in Overall F1 via soft-prompting, it scores only 17.94 on $\mathcal{D}_B$, whereas FaithKV reaches 23.14, surpassing both all KV baselines and Oracle-k while using 25\% fewer bytes than Oracle-k.

Across all five benchmarks, FaithKV also outperforms full-layer BF16 C2C-Adapt on both Overall and $\mathcal{D}_B$ while using $65\times$ to $175\times$ less bandwidth, and surpasses T2T-Blind and T2T-Q-Guided by 9 to 24~F1 or accuracy. On the closed-form benchmarks, FaithKV attains 95.52\% overall and 91.89\% $\mathcal{D}_B$ accuracy on QASC at 14.1~KiB, gaining 6.6 to 8.0 $\mathcal{D}_B$ points over all KV baselines near Oracle-Text, and reaches 92.74\% $\mathcal{D}_B$ on StrategyQA, which is 15.1 to 22.9 points above XKV, LCF-X, and C2C-Adapt.

\subsection{Generalization and Faithfulness Audit}\label{sec:exp_cross}

\begin{table*}[t]
\caption{Qwen3-0.6B $\to$ 8B scaling with QK-Norm across three open-ended benchmarks at uniform 500~Mbps Wi-Fi~6, with 100~Mbps sweeps in Appendix~\ref{app:sys} and QASC/StrategyQA diagnostics in Appendix~\ref{app:shortcut}. \texttt{Chg\%} is donor-swap flip rate, and $^\dagger$ marks shortcuts with near-zero $\Delta_d$.}
\label{tab:q3_audit}
\vspace{-4pt}
\vskip 0.08in
\centering
\small
\setlength{\tabcolsep}{4pt}
\resizebox{\textwidth}{!}{%
\begin{tabular}{llccccc}
\toprule
Dataset & Method & Overall F1/Acc & $\mathcal{D}_B$ F1/Acc & $\Delta_d$ (All / $\mathcal{D}_B$) & \texttt{Chg\%} & Wire (KiB) \\
\midrule
\textbf{HotpotQA} & Edge-Only & 53.21 & 19.32 & -- & -- & 0 \\
 & XKV / LCF-X & 58.50 / 57.02 & 24.59 / 21.88 & $-0.14$/$-0.18$ $\mid$ $-0.05$/$-0.35$ & 2.6 / 4.2\% & 336 / 112 \\
 & C2C-Adapt & 57.50 & 21.98 & $+0.02$ / $-0.05$ & 4.7\% & 57,275 \\
 & \textbf{FaithKV} & \textbf{66.89} & \textbf{46.96} & \textbf{$+13.97$ / $+32.82$} & \textbf{45.1\%} & 337 \\
\midrule
\textbf{MuSiQue} & Edge-Only & 34.53 & 12.68 & -- & -- & 0 \\
 & XKV / LCF-X & 47.75$^\dagger$ / 46.51$^\dagger$ & 24.92$^\dagger$ / 23.67$^\dagger$ & $-0.20$/$-0.15$ $\mid$ $-0.21$/$-0.08$ & 4.2 / 4.6\% & 336 / 112 \\
 & C2C-Adapt & 46.09 & 22.34 & $+0.65$ / $+0.60$ & 12.5\% & 57,344 \\
 & \textbf{FaithKV} & \textbf{47.78} & \textbf{27.71} & \textbf{$+5.47$ / $+13.37$} & \textbf{53.0\%} & 340 \\
\midrule
\textbf{LongMemEval} & Edge-Only & 13.20 & 12.28 & -- & -- & 0 \\
 & XKV / LCF-X & 15.22 / 9.62 & 15.18 / 11.17 & $-0.17$/$0.00$ $\mid$ $-0.53$/$-0.43$ & 8.3 / 8.3\% & 336 / 112 \\
 & C2C-Adapt & 11.81 & 16.49 & $+1.85$ / $+1.88$ & 26.7\% & 57,344 \\
 & \textbf{FaithKV} & \textbf{30.74} & \textbf{35.64} & \textbf{$+15.17$ / $+25.61$} & \textbf{93.3\%} & 547 \\
\bottomrule
\end{tabular}%
}
\vspace{-6pt}
\end{table*}

Table~\ref{tab:q3_audit} evaluates a $13.3\times$ scale gap from Qwen3-0.6B to Qwen3-8B with QK-Norm across all three KV-cache baseline families, with full subset breakdowns in Table~\ref{tab:app_shortcut}, 100~Mbps bootstrap confidence intervals in Table~\ref{tab:app_boot}, and multi-bandwidth sweeps from 2 to 500~Mbps in Table~\ref{tab:app_pareto}. Because Qwen3-0.6B has an $8\times$ wider per-token KV layout than Qwen2.5-0.5B, we report FaithKV at a uniform 500~Mbps Wi-Fi~6 operating point that matches Qwen2.5's ${\sim}5$~ms wire latency budget and places HotpotQA and MuSiQue at virtually equal wire volume to XKV, using 337 and 340~KiB versus XKV's fixed 336~KiB, whereas fixed-slot baselines cannot adapt to link bandwidth. Across all three open-ended benchmarks, XKV, LCF-X, and C2C-Adapt again exhibit faithfulness collapse. Their $\Delta_d$ values hover near or below zero, only 2.6\% to 12.5\% of HotpotQA and MuSiQue predictions flip under donor swaps, and C2C-Adapt consumes 56~MiB per query, which is $105\times$ to $170\times$ the wire volume of FaithKV.

In contrast, FaithKV flips 45.1\% to 93.3\% of predictions under donor swaps within 5.5 to 9.0~ms of wire time while outperforming all evaluated KV-based baselines on $\mathcal{D}_B$ across all three benchmarks. It reaches 66.89 Overall and 46.96 $\mathcal{D}_B$ F1 on HotpotQA with $\Delta_d = +32.82$, matches XKV on MuSiQue Overall F1 at 47.78 versus 47.75 at similar wire volume while improving $\mathcal{D}_B$ F1 from 24.92 to 27.71 and attaining a donor gain of $+13.37$ compared with $-0.15$ for XKV, and achieves 30.74 Overall and 35.64 $\mathcal{D}_B$ F1 on LongMemEval with $\Delta_d = +25.61$. Generalization across model families on Llama-3.2-1B to 3B across all five benchmarks in Appendix~\ref{app:llama3} reproduces the same pattern, where 13 of the 15 baseline evaluations exhibit absolute donor gains below one point on $\mathcal{D}_B$ while FaithKV preserves faithfulness. Zero-shot transfer of the frozen HotpotQA-trained pipeline verbatim to MuSiQue and LongMemEval in Appendix~\ref{app:zeroshot} further attains $+15.89$ and $+33.99$ $\mathcal{D}_B$ $\Delta_d$ without target training.

These audits also explain why pooled baselines occasionally match aggregate accuracy despite near-zero $\Delta_d$. On benchmarks with strong binary priors such as StrategyQA or heavy edge parametric knowledge such as QASC and MuSiQue, standard NLL-trained pooling adapters act empirically as content-insensitive soft prompts perturbing $\mathcal{C}_E(A)$ rather than reading $B$, leaving accuracy unchanged under donor swaps in Table~\ref{tab:app_shortcut}. By preserving $\mathcal{C}_E(A)$ and translating denoised evidence onto the native edge manifold, FaithKV avoids this shortcut across Qwen2.5 and Qwen3 open-ended benchmarks. To probe content dependence beyond disjoint-donor shifts, Appendix~\ref{app:shortcut} evaluates 200 minimal factual intervention pairs on HotpotQA $\mathcal{D}_B$ that swap only the target answer entity in $B$. After entity swaps, XKV keeps its stale-answer F1 nearly unchanged from 21.33 to 20.68 with only 0.25 new-target F1, whereas online FaithKV suppresses the stale answer from 41.52 to 10.82 with a 63.5\% flip rate and 7.23 new-target F1, rising to 16.44 new-target F1 under Oracle-KV in Table~\ref{tab:app_factual}. These results confirm substantially stronger content dependence than XKV under single-entity edits.

\subsection{Causal Ablations and Stability}\label{sec:exp_ablation}

\begin{table*}[t]
\caption{Component ablations, mechanism controls, clean-input and donor-margin baseline controls, and 3-seed stability on HotpotQA from Qwen2.5-0.5B to 3B. Bold $\Delta_d$ highlights faithfulness collapse, and dashes mark non-applicable Oracle-KV rows.}
\label{tab:ablation}
\vspace{-4pt}
\vskip 0.08in
\centering
\small
\setlength{\tabcolsep}{5pt}
\resizebox{\textwidth}{!}{%
\begin{tabular}{lcccccc}
\toprule
Ablation Variant & Overall EM / F1 & $\mathcal{D}_B$ F1 & Donor $\mathcal{D}_B$ & $\Delta_d$ ($\mathcal{D}_B$) & Oracle-KV F1 & Wire (KiB) \\
\midrule
\textbf{Full FaithKV (4L INT4)} & 46.60 / 61.55 & 39.36 & 11.86 & +27.50 & 68.72 & 53.7 \\
\textit{Handshake}: Donor-KV & 38.44 / 50.53 & 11.86 & 11.86 & 0.00 & -- & 52.8 \\
\textit{Handshake}: Shuffled-Query & 38.93 / 51.49 & 18.55 & 11.86 & +6.69 & -- & 54.1 \\
\textit{Handshake}: Local-Blind & 39.74 / 52.33 & 22.23 & 11.86 & +10.37 & -- & 43.2 \\
\midrule
\textit{Translator}: w/o Ridge Init & 43.03 / 55.76 & 20.23 & 20.16 & \textbf{+0.07} & 55.03 & 53.7 \\
\textit{Translator}: w/o Manifold Lock & 42.66 / 55.11 & 17.54 & 16.89 & \textbf{+0.65} & 54.45 & 53.7 \\
\textit{Translator}: Random Frozen Projection & 41.04 / 53.24 & 17.38 & 16.49 & \textbf{+0.89} & 53.59 & 53.7 \\
\textit{Translator}: Trainable Native Projection & 46.06 / 61.42 & 37.14 & 12.96 & +24.18 & 67.12 & 53.7 \\
\textit{Translator}: Ridge + Direct KV & 46.38 / 61.09 & 36.02 & 14.29 & +21.73 & 67.44 & 53.7 \\
\textit{Translator}: w/o Donor Margin & 45.68 / 60.46 & 37.13 & 14.15 & +22.98 & 66.93 & 53.7 \\
\textit{Translator}: w/o Denoise \& Conv1d & 46.87 / 61.84 & 38.81 & 14.22 & +24.59 & 68.98 & 53.7 \\
\midrule
\textit{Baseline+$\mathcal{L}_{\mathrm{margin}}$}: XKV + Donor Margin & 44.44 / 58.05 & 23.20 & 23.11 & \textbf{+0.10} & -- & 36.0 \\
\textit{Baseline+$\mathcal{L}_{\mathrm{margin}}$}: LCF-X + Donor Margin & 44.11 / 56.92 & 21.26 & 21.24 & \textbf{+0.02} & -- & 12.0 \\
\textit{Clean-Input}: OracleChunks + XKV & 44.92 / 58.37 & 23.73 & 23.85 & \textbf{$-$0.12} & -- & 36.0 \\
\textit{Clean-Input}: OracleChunks + LCF-X & 44.22 / 57.06 & 21.35 & 21.00 & \textbf{+0.35} & -- & 12.0 \\
\midrule
\textbf{3-Seed Mean $\pm$ Std} & 46.90$\pm$0.30 / 61.49$\pm$0.06 & 38.19$\pm$1.10 & 13.30$\pm$2.67 & +24.90$\pm$3.60 & 68.64$\pm$1.18 & 53.7$\pm$0.7 \\
\bottomrule
\end{tabular}%
}
\vspace{-6pt}
\end{table*}

\begin{figure}[t]
  \centering
  \includegraphics[width=0.49\columnwidth]{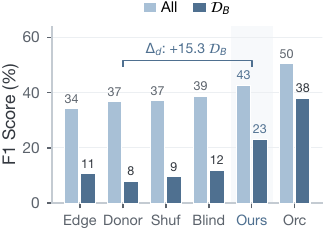}\hfill
  \includegraphics[width=0.49\columnwidth]{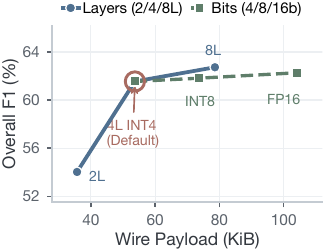}
  \vspace{-4pt}
  \caption{Cross-dataset handshake causality and compression knee analysis. \textbf{Left:} monotonic handshake ablation ladder on MuSiQue. \textbf{Right:} anchor-layer count and quantization bit-width sensitivity on HotpotQA confirming 4-layer INT4 as the efficiency knee.}
  \label{fig:abl_handshake}
  \vspace{-4pt}
\end{figure}

Table~\ref{tab:ablation} and Figure~\ref{fig:abl_handshake} dissect causal contributions, with baseline controls, layer-wise alignment, and additional HotpotQA plots in Appendix~\ref{app:ablation_figs}. First, handshaking forms a strict monotonic ladder from Donor-KV at 11.86 to Shuffled-Query at 18.55, Local-Blind at 22.23, and FaithKV at 39.36 on HotpotQA $\mathcal{D}_B$, mirrored on MuSiQue in the left panel of Figure~\ref{fig:abl_handshake}.

Second, translator controls separate geometric initialization from native-projection locking. Removing ridge warm-start, replacing native KV projections with a randomly initialized direct KV head in w/o Manifold Lock, or substituting a Random Frozen Projection all collapse $\mathcal{D}_B$ $\Delta_d$ from $+27.50$ to $+0.07$, $+0.65$, and $+0.89$, establishing step-zero alignment to the native edge space as the primary prerequisite against collapse. Applying ridge initialization directly to target KV states in Ridge + Direct KV recovers $\Delta_d = +21.73$ and 36.02 $\mathcal{D}_B$, while unfreezing native projections yields $+24.18$ and 37.14. Crucially, Table~\ref{tab:app_align} exposes a divergence between representation reconstruction and functional faithfulness: Ridge + Direct KV achieves far higher raw KV cosine similarity than Full FaithKV at 0.9201 versus 0.7964 on keys and 0.6593 versus 0.4444 on values, yet trails Full FaithKV by 3.34 $\mathcal{D}_B$ F1 and 5.77 $\Delta_d$, showing that frozen native normalization and shared-hidden projections provide vital functional regularization beyond raw MSE fit. Donor margin and denoising Conv1d serve as secondary regularizers, retaining $\Delta_d = +22.98$ and $+24.59$ when removed. Finally, baseline controls show that neither adding donor-margin supervision nor removing retrieval noise alone suffices to prevent collapse in the evaluated pooling translators: retraining XKV and LCF-X with $\mathcal{L}_{\mathrm{margin}}$ still collapses to $+0.10$ and $+0.02$, and feeding 100\% oracle gold chunks with zero distractors in Clean-Input still collapses to $-0.12$ and $+0.35$.

Third, the right panel of Figure~\ref{fig:abl_handshake} confirms 4-layer INT4 as the compression knee: moving from 2 to 4 layers gains 7.53~F1, whereas 8 layers add 46\% more bytes for 1.18~F1, and INT4 cuts wire bytes by 27\% to 48\% versus INT8 and FP16 while matching Oracle-KV and $\Delta_d$. Across three seeds, FaithKV converges tightly at $61.49 \pm 0.06$~F1 overall and $+24.90 \pm 3.60$ on $\Delta_d$.

\subsection{Bandwidth Elasticity and System Efficiency}\label{sec:exp_sys}

\begin{figure}[t]
  \centering
  \includegraphics[width=0.49\columnwidth]{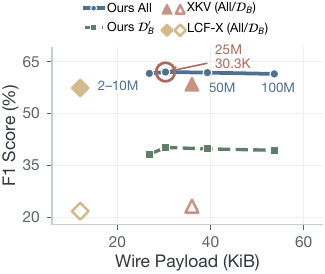}\hfill
  \includegraphics[width=0.49\columnwidth]{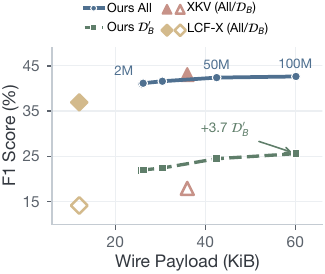}
  \vspace{-4pt}
  \caption{Zero-retraining Pareto curves from 2 to 100~Mbps on Qwen2.5, where M and K denote Mbps and KiB. \textbf{Left:} HotpotQA. \textbf{Right:} MuSiQue. Baseline markers show overall and $\mathcal{D}_B$ F1, and dashed curves show inline $\mathcal{D}_B'$ from Table~\ref{tab:app_pareto}.}
  \label{fig:pareto}
  \vspace{-4pt}
\end{figure}

\begin{figure}[t]
  \centering
  \includegraphics[width=0.49\columnwidth]{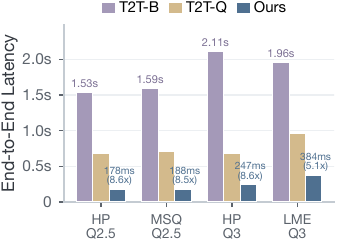}\hfill
  \includegraphics[width=0.49\columnwidth]{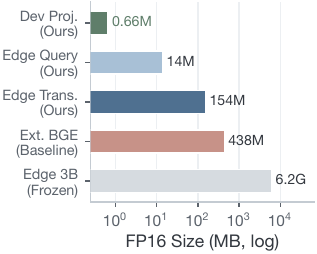}
  \vspace{-4pt}
  \caption{System efficiency and deployment footprint. \textbf{Left:} same-server GPU end-to-end latency comparing T2T-Blind (T2T-B), T2T-Q-Guided (T2T-Q), and FaithKV (Ours, compute plus TX) across HotpotQA (HP), MuSiQue (MSQ), and LongMemEval (LME) on Qwen2.5 (Q2.5) and Qwen3 (Q3). \textbf{Right:} FP16 parameter footprint of device projector (Dev Proj.), edge query generator (Edge Query), edge translator (Edge Trans.), external BGE (Ext.\ BGE), and frozen edge 3B.}
  \label{fig:sys}
  \vspace{-4pt}
\end{figure}

Figure~\ref{fig:pareto} illustrates zero-retraining Pareto elasticity across a $50\times$ wireless bandwidth sweep from 2 to 100~Mbps, with raw numbers up to 500~Mbps in Table~\ref{tab:app_pareto}. On MuSiQue, FaithKV smoothly scales uploads from 25.9 to 60.2~KiB as F1 rises from 41.01 to 42.64. On HotpotQA, 25~Mbps hits a sweet spot at 30.3~KiB with under 10~ms of wire transmission and peak 61.97~F1.

Figure~\ref{fig:sys} breaks down end-to-end latency and parameter footprint, with full timings and measurement protocol in Table~\ref{tab:app_t2t}. On the same server GPU, FaithKV completes full inference in 178 to 384~ms, achieving a $5.1\times$ to $8.6\times$ speedup over T2T-Blind and $2.5\times$ to $3.8\times$ over T2T-Q-Guided, while compressing wireless TX to 4.4 to 9.0~ms versus approximately 503 to 940~ms for C2C-Adapt. On Qwen3 LongMemEval, T2T-Q-Guided reaches higher F1 at 36.01 versus 30.74 by feeding plaintext summaries to the 8B edge model, yet at $2.5\times$ higher latency. To disentangle evidence selection from cross-model representation transfer, Table~\ref{tab:app_handshake_text} introduces Handshake-Text as a relaxed-constraint plaintext reference transmitting the exact chunks selected by FaithKV. On MuSiQue, evidence selection accounts for 14.70 of the 16.00 overall F1 gap to Oracle-Text, while replacing plaintext prefilling with sparse INT4 KV transfer adds 1.30~F1, compared with 7.90 and 5.70~F1 on HotpotQA. On $\mathcal{D}_B$, these representation gaps widen to 12.46 and 21.06~F1 on MuSiQue and HotpotQA, reinforcing the need to evaluate device-side information utilization beyond aggregate accuracy. Direct plaintext transfer achieves lower latency and wire cost when permitted, whereas FaithKV addresses collaboration under KV-only interfaces. These simulated-link timings combine measured GPU compute with analytical TX rather than profiling mobile radio energy. For Qwen2.5-0.5B to 3B, FaithKV adds 0.66~MB of FP16 adapter parameters on-device and 167.7~MB on the edge.

Finally, calibrating the Stage-1 entropy gate on validation splits across all three pairs tightens cross-hop QA to $\tau_H^* \le 0.02$ with 98.3\% to 100\% offloading, confirming that cross-hop queries should offload fully. On single-hop conversational memory in LongMemEval, enabling local routing at $\tau_H=0.4$ lifts $\mathcal{D}_B$ F1 across all three pairs to 31.37 on Qwen2.5, 46.82 on Qwen3, and 20.99 on Llama-3.2 while reducing communication overhead, with Qwen2.5 and Llama-3.2 breakdowns in Appendix~\ref{app:q25} and Appendix~\ref{app:llama3}.

\section{Related Work}

\paragraph{Cross-Model KV-Cache Communication.}
Recent methods transfer KV caches directly across heterogeneous LLMs. C2C~\cite{fu2026cache} projects full-layer states via token-aligned MLPs assuming identical prompts, incurring tens of MiB and low content dependence when $B \neq A$. XKV~\cite{liu2026dual} and LCF-X~\cite{rossi2026latent} pool source KV states into fixed slots and residually fuse them into the receiver cache, which our audits show collapses to content-insensitive shortcuts on noisy histories. FaithKV instead transfers selective anchor-layer chunks via ridge initialization, frozen native projections, and zero-tampering mounting to preserve functional faithfulness.

\paragraph{Homogeneous KV Compression and RAG Reuse.}
Single-model KV compression via eviction~\cite{zhang2023h2o,li2024snapkv,xiao2024efficient}, chunking~\cite{liu2026chunkkv,zhang2026litekv}, and per-channel quantization~\cite{liu2024kivi}, as well as RAG cache reuse~\cite{yao2025cacheblend,lu2025turborag,liu2024cachegen}, assume a homogeneous backbone and cannot resolve cross-architecture mismatches in dimension, depth, or QK-Norm, nor asymmetric cross-hop retrieval. FaithKV adapts attention-sink debiasing, late interaction~\cite{khattab2020colbert}, and per-channel quantization into a frozen heterogeneous device-edge pipeline.

\paragraph{Device-Edge Collaboration and Text Compression.}
Personalized assistants increasingly pair on-device LLMs with edge or cloud models~\cite{gunter2024apple,narayan2025cost}. Hybrid routing~\cite{ding2024hybrid} offloads entire prompts, speculative decoding~\cite{leviathan2023fast} assumes shared contexts, and multi-round collaboration~\cite{narayan2025cost} or text summarization~\cite{xu2024recomp} incurs iterative exchanges or on-device decoding latency and entity loss. FaithKV achieves single-round-trip, retriever-free KV collaboration under KV-only interfaces.
\section{Conclusion}

We studied asymmetric device-edge collaborative inference across frozen heterogeneous LLMs under KV-only interfaces. Through disjoint-donor counterfactual auditing and device-unique stratification, we diagnosed cross-hop retrieval blind spots, dense KV wireless walls, and faithfulness collapse in pooled or unconstrained adapters. To address these failures, we introduced \textbf{FaithKV}, combining dual-view semantic handshaking, bandwidth-adaptive sparse INT4 uploading, and ridge-initialized, native-projection-locked edge translation. Across two model families, three cross-architecture pairs, and five benchmarks, FaithKV delivers strong accuracy and counterfactual faithfulness gains at tens to a few hundred KiB. Ablations confirm that step-zero ridge alignment prevents collapse while frozen native-projection locking provides crucial downstream functional regularization beyond raw KV reconstruction fidelity. Extending calibration to cross-vocabulary pairs, strengthening binary-task supervision, and profiling mobile hardware energy remain important future directions in Appendix~\ref{app:limitations}.

\section*{Impact Statement}

This paper presents work whose goal is to advance the field of Machine Learning. There are many potential societal consequences of our work, none of which we feel must be specifically highlighted here.

\bibliography{example_paper}
\bibliographystyle{icml2027}

\newpage
\appendix
\onecolumn
\setcounter{table}{0}
\renewcommand{\thetable}{A\arabic{table}}

\section{Experimental Setup and Protocols}\label{app:setup}

\subsection{Benchmarks and Subset Stratification Definition}
Table~\ref{tab:app_datasets} summarizes the five asymmetric device-edge collaboration benchmarks, covering exact split sizes in evaluation directions, average on-device history length and gold evidence chunks, answer formats, and evaluation metrics. Each multi-hop example with two complementary supporting passages generates two symmetric evaluation directions by assigning one passage to the edge context $A$ and the other, mixed with distractors, to the private on-device history $B$. To keep training budget and test statistical power uniform across the three large-scale benchmarks, HotpotQA, MuSiQue, and QASC are each standardized to 7,320 training, 814 validation, and 926 test source questions, yielding 14,640, 1,628, and 1,852 evaluation directions respectively, whereas StrategyQA and LongMemEval retain their full available splits.

\begin{table}[h]
\caption{Summary of the five asymmetric device-edge benchmarks, reporting evaluation-direction splits, average on-device chunks alongside gold chunks, average on-device words, answer formats, and primary metrics.}
\label{tab:app_datasets}
\vskip 0.08in
\centering
\small
\setlength{\tabcolsep}{3.5pt}
\begin{tabular}{llccccc}
\toprule
Dataset & Task & Train/Dev/Test & $B$ Chunks (Gold) & $B$ Words & Answer & Metric \\
\midrule
HotpotQA & 2-hop QA & 14,640/1,628/1,852 & 39.0 (1.24) & 969 & Free-form span & F1 \\
MuSiQue & 2--4-hop QA & 14,640/1,628/1,852 & 70.4 (3.81) & 1,692 & Free-form span & F1 \\
QASC & Science QA & 14,640/1,628/1,852 & 16.0 (1.00) & 142 & 8-way (A--H) & Acc \\
StrategyQA & Binary QA & 3,664/458/458 & 16.3 (1.35) & 186 & Binary (Yes/No) & Acc \\
LongMemEval & Conv.\ memory & 138/12/60 & 11.5 (1.00) & 606 & Free-form span & F1 \\
\bottomrule
\end{tabular}
\end{table}

\paragraph{Subset Stratification Definition.}
We partition each benchmark into edge-supported $\mathcal{D}_A$ and device-unique $\mathcal{D}_B$ by normalizing answer strings via lowercasing, article and punctuation stripping, and whitespace collapsing, then checking exact normalized substring presence in edge context $A$ and device history $B$. Specifically, $\mathcal{D}_A$ contains directions whose normalized answer appears in $A$, and $\mathcal{D}_B$ contains directions whose normalized answer appears in $B$ and not in $A$. For QASC multiple-choice questions, matching uses the gold option text rather than the choice letter, and for StrategyQA, matching checks evidence keyword attribution in the supporting facts. Directions whose normalized answer appears in neither $A$ nor $B$ due to abstractive wording or implicit reasoning remain in the overall evaluation but are excluded from both subsets, accounting for 21 directions on MuSiQue, 438 on QASC, and 236 on StrategyQA.

\subsection{Cross-Architecture Model Pairs}
Table~\ref{tab:app_models} summarizes the architectural configurations of all three heterogeneous pairs, with single-head dimension denoted $d_h$. Given device depth $L_D$, we select $|\mathcal{I}|=4$ evenly spaced 0-indexed anchor layers from $L_D / 4.5$ to $L_D - 1$ rounded to the nearest integer, always including the final layer. All backbone weights remain strictly frozen.

\begin{table}[h]
\caption{Architectural parameters and uniform anchor layers $\mathcal{I}$ across all three heterogeneous model pairs.}
\label{tab:app_models}
\vskip 0.08in
\centering
\small
\setlength{\tabcolsep}{3.5pt}
\begin{tabular}{lrllll}
\toprule
Model Pair & Scale & Device ($L_D$/KV/$d_h$/$d_D$) & Edge ($L_E$/KV/$d_h$/$d_E$) & Arch.\ Features & Anchor $\mathcal{I}$ \\
\midrule
Qwen2.5-0.5B $\to$ 3B & $6.0\times$ & 24L/2/64/896 & 36L/2/128/2048 & GQA, QKV Bias, Std.\ RoPE & [5, 11, 17, 23] \\
Qwen3-0.6B $\to$ 8B & $13.3\times$ & 28L/8/128/1024 & 36L/8/128/4096 & GQA, QK-Norm, No Bias & [6, 13, 20, 27] \\
Llama-3.2-1B $\to$ 3B & $3.0\times$ & 16L/8/64/2048 & 28L/8/128/3072 & GQA, Scaled RoPE, No Bias & [4, 7, 11, 15] \\
\bottomrule
\end{tabular}
\end{table}

\subsection{Default Hyperparameters and Byte Verification}
Table~\ref{tab:app_hparams} lists all default hyperparameters and module footprints. All reported FaithKV wire bytes are verified via actual bit-packing serialization and deserialization, such as the fixed 3,084~B FP16 downlink plus roughly 520~B per token INT4 uplink on Qwen2.5-0.5B.

\begin{table}[h]
\caption{Default hyperparameters, training setup, and FP16 parameter footprint ledger.}
\label{tab:app_hparams}
\vskip 0.08in
\centering
\small
\setlength{\tabcolsep}{6pt}
\begin{tabular}{llp{8.6cm}}
\toprule
Stage / Module & Hyperparameter or Component & Default Value / Specification \\
\midrule
\textbf{Stage 1} & Multi-view queries $M$, shared dim $d_r$ & $M=6$, $d_r=256$ (FP16 downlink fixed 3,084~B $\approx 3.0$~KiB) \\
(Handshake) & Local probe \& sink suppression & Top-25\% token mean per chunk, clipping first 4 sink tokens to median \\
 & Edge view aggregation weights & $0.4 \times \text{Max} + 0.3 \times \text{Top3Mean} + 0.3 \times \text{Mean}$ \\
 & Query Gen / Device Projector size & 14.00~MB (Edge, 7.00M) / \textbf{0.66~MB} (Device, 331K, $<0.3$~ms) \\
\midrule
\textbf{Stage 2} & Entropy fusion gate $\gamma(H(p_D))$ & $[\gamma_0, \gamma_1] = [0.88, 0.98]$, sigmoid slope 1.2, center 0.8 \\
(Uplink) & Bandwidth truncation \& chunk cap & Greedy $1 \le k \le 4$, $\tau=0.35$, $\eta=0.20$~s$^{-1}$, chronological order \\
 & Anchor layers \& quantization & $|\mathcal{I}|=4$, per-channel symmetric INT4 ($b=4$, real bit-packing) \\
 & De-RoPE / Re-RoPE round-trip error & $<4.8 \times 10^{-7}$ \\
\midrule
\textbf{Stage 3} & Source window \& local conv & 3 adjacent anchor layers per edge layer, identity-init $\psi_\ell$ ($k=3$), residual rank 128 \\
(Translator) & Centered closed-form Ridge & $\lambda_0=0.05$ (\texttt{float64}, 138--256 aligned samples, rel.\ NMSE 0.05--0.36) \\
 & Translator size (Qwen2.5-3B) & 153.68~MB (Edge, 76.84M, ${\sim}2.5\%$ of 3B backbone) \\
\midrule
\textbf{Offline} & Stage A \& B schedule & Stage A: 3,000 steps, batch size 16, LR $2{\times}10^{-4}$, $(\lambda_b,\lambda_o)=(0.5,0.1)$, and Stage B: 1,200 steps, batch size 16, LR $10^{-4}$ \\
(Stage A \& B) & Stage B weights $(\lambda_k, \lambda_m, \lambda_d)$ & $(0.5, 0.1, 0.25)$, KD temp 2.0, margin $\delta=0.50$ (0.15 for StrategyQA) \\
 & Training noise injection & Random 0--4 distractor chunks (total $\le 4$) + simulated per-channel INT4 \\
\bottomrule
\end{tabular}
\end{table}

\FloatBarrier

\subsection{Baseline Implementations and Reference Bounds}\label{app:baselines}
All baselines share the identical frozen backbones, data splits, prompt templates, and greedy decoding settings. For text-to-text collaboration, \textbf{T2T-Blind} prompts the on-device LLM to summarize $B$ without seeing $Q$, whereas \textbf{T2T-Q-Guided} conditions on-device summarization on $Q$ alone without edge context $A$, transmitting plaintext summaries to the edge. For fixed-slot pooled KV communication, \textbf{XKV}~\cite{liu2026dual} compresses the full on-device KV history into three fixed latent slots per layer and residually fuses them into the edge cache, while \textbf{LCF-X}~\cite{rossi2026latent} applies two-level fixed-slot pooling with residual fusion, with both trained under standard NLL on the identical training splits. For full-layer KV mapping, since original C2C~\cite{fu2026cache} assumes identical prompts where $A=B$ with one-to-one token alignment, our adaptation \textbf{C2C-Adapt} retains its layer-wise gated-MLP KV projection and concatenates projected BF16 states after $\mathcal{C}_E(A)$ under the same evaluation protocol. For reference bounds, \textbf{Edge-Only} decodes $Q$ from $\mathcal{C}_E(A)$ without any device information, \textbf{Oracle-KV} feeds ground-truth support chunks through FaithKV's 4-layer INT4 translator to isolate retrieval error, \textbf{Handshake-Text} uploads the exact FaithKV-selected chunks as raw text for edge prefill to quantify the gap to plaintext transfer, and \textbf{Oracle-Text} appends ground-truth plaintext support chunks directly to $A$ as the plaintext ceiling.

\section{Extended Main Results and Statistical Significance}

\subsection{Full Breakdown on Qwen2.5-0.5B $\to$ \texttt{3B}}\label{app:q25}

Table~\ref{tab:app_q25} supplements Table~\ref{tab:main_q25} with exact match EM, chunk recall, Donor-KV baselines, and optional low-entropy local routing denoted FaithKV Routed. Three additional insights emerge from the full metrics. First, exact-match gains closely mirror F1 improvements. On HotpotQA, FaithKV attains 46.60 Overall EM and 81.16\% chunk recall, lifting $\mathcal{D}_B$ EM from 4.91 for Donor-KV to 22.22, while on MuSiQue it reaches 32.18 Overall EM and 12.28 $\mathcal{D}_B$ EM. Second, optional entropy routing proves particularly effective on long-horizon conversational memory. On LongMemEval, bypassing noisy offloads on low-entropy queries raises performance from 21.11 and 23.47 to 26.11 and 31.37 with $\Delta_d = +29.18$ on $\mathcal{D}_B$ while cutting average wire payload from 94.1 to 86.1~KiB. On QASC, offloading 82.7\% of queries cuts traffic to 11.7~KiB while maintaining 90.69\% $\mathcal{D}_B$ accuracy. Third, across QASC and StrategyQA, FaithKV achieves 96.65\% to 99.78\% chunk recall, closing nearly the entire gap to Oracle-KV.

\begin{table}[h]
\caption{Full five-benchmark breakdown on Qwen2.5-0.5B $\to$ 3B, including EM, chunk recall, and optional entropy routing. All five benchmarks report the same five core rows, with FaithKV Routed additionally shown on QASC at 82.7\% offloading and LongMemEval where local routing is active, while on HotpotQA, MuSiQue, and StrategyQA, validation calibration converges to 98.3\% to 100\% offloading matching FaithKV.}
\label{tab:app_q25}
\vskip 0.08in
\centering
\small
\setlength{\tabcolsep}{4pt}
\begin{tabular}{llccccc}
\toprule
Dataset ($n$) & Method & Overall (EM/F1) & $\mathcal{D}_B$ (EM/F1) & $\Delta_d$ (All/$\mathcal{D}_B$) & Recall & KiB \\
\midrule
\textbf{HotpotQA} & Edge-Only & 39.58/51.13 & 7.65/17.59 & -- & -- & 0 \\
($1,852$) & Donor-KV & 38.44/50.53 & 4.91/11.86 & 0.00/0.00 & -- & 52.8 \\
 & FaithKV (Oracle-k) & \textbf{47.08}/61.46 & 21.65/38.34 & $+10.93$/$+26.48$ & 64.07\% & \textbf{31.9} \\
 & \textbf{FaithKV} & 46.60/\textbf{61.55} & \textbf{22.22/39.36} & \textbf{$+11.02$/$+27.50$} & \textbf{81.16\%} & 53.7 \\
 & \textit{Oracle-KV} & \textit{52.54/68.72} & \textit{31.31/53.01} & \textit{$+18.19$/$+41.15$} & \textit{100.0\%} & \textit{28.6} \\
\midrule
\textbf{MuSiQue} & Edge-Only & 25.70/34.17 & 3.71/10.63 & -- & -- & 0 \\
($1,852$) & Donor-KV & 27.97/36.71 & 2.32/7.84 & 0.00/0.00 & -- & 59.4 \\
 & FaithKV (Oracle-k) & \textbf{32.51/42.76} & 12.05/22.88 & $+6.05$/$+15.04$ & \textbf{54.35\%} & 80.3 \\
 & \textbf{FaithKV} & 32.18/42.69 & \textbf{12.28/23.14} & \textbf{$+5.98$/$+15.30$} & 47.74\% & \textbf{60.2} \\
 & \textit{Oracle-KV} & \textit{38.28/50.43} & \textit{23.64/37.86} & \textit{$+13.72$/$+30.02$} & \textit{100.0\%} & \textit{73.7} \\
\midrule
\textbf{QASC} & Edge-Only & 86.93\% & 79.13\% & -- & -- & 0 \\
($1,852$) & Donor-KV & 91.47\% & 83.48\% & 0.00\%/0.00\% & -- & 11.1 \\
 & FaithKV (Oracle-k) & 95.46\% & \textbf{92.19\%} & $+3.99\%$/\textbf{$+8.71\%$} & 97.79\% & \textbf{10.9} \\
 & \textbf{FaithKV} & \textbf{95.52\%} & 91.89\% & \textbf{$+4.05\%$}/$+8.41\%$ & \textbf{99.78\%} & 14.1 \\
 & FaithKV (Routed) & 92.71\% & 90.69\% & $+1.24\%$/$+7.21\%$ & -- & 11.7 \\
 & \textit{Oracle-KV} & \textit{95.84\%} & \textit{92.79\%} & \textit{$+4.37\%$/$+9.31\%$} & \textit{100.0\%} & \textit{7.8} \\
\midrule
\textbf{StrategyQA} & Edge-Only & 69.21\% & 96.09\% & -- & -- & 0 \\
($458$) & Donor-KV & 73.14\% & 94.42\% & 0.00\%/0.00\% & -- & 17.8 \\
 & FaithKV (Oracle-k) & \textbf{76.20\%} & \textbf{93.85\%} & \textbf{$+3.06\%$}/$-0.57\%$ & 92.32\% & \textbf{15.6} \\
 & \textbf{FaithKV} & 75.33\% & 92.74\% & $+2.19\%$/$-1.68\%$ & \textbf{96.65\%} & 20.8 \\
 & \textit{Oracle-KV} & \textit{76.20\%} & \textit{93.85\%} & \textit{$+3.06\%$/$-0.57\%$} & \textit{100.0\%} & \textit{12.3} \\
\midrule
\textbf{LongMemEval} & Edge-Only & 0.00/7.29 & 0.00/3.07 & -- & -- & 0 \\
($60$) & Donor-KV & 0.00/8.11 & 0.00/2.19 & 0.00/0.00 & -- & 78.5 \\
 & FaithKV (Oracle-k) & 13.33/22.97 & 18.42/26.58 & $+14.86$/$+24.39$ & 68.33\% & \textbf{64.2} \\
 & \textbf{FaithKV} & 10.00/21.11 & 15.79/23.47 & $+13.00$/$+21.28$ & \textbf{81.67\%} & 94.1 \\
 & \textbf{FaithKV (Routed)} & \textbf{15.00/26.11} & \textbf{23.68/31.37} & \textbf{$+18.00$/$+29.18$} & -- & 86.1 \\
 & \textit{Oracle-KV} & \textit{16.67/27.87} & \textit{23.68/33.95} & \textit{$+19.76$/$+31.76$} & \textit{100.0\%} & \textit{56.1} \\
\bottomrule
\end{tabular}
\end{table}

\subsection{Question-Clustered Paired Bootstrap 95\% Confidence Intervals}\label{app:bootstrap}

Table~\ref{tab:app_boot} reports 2,000-resample Paired Bootstrap 95\% confidence intervals and two-sided $p$-values clustered by source question ID across all 10 Qwen2.5 and Qwen3 runs at 100~Mbps, where $q$ denotes unique source questions, $n$ denotes evaluation directions, and $\Delta_b$ denotes handshake gain over Local-Blind. Clustering resamples by source question accounts for within-question correlation between symmetric evaluation directions. Across all six open-domain multi-hop QA and long-horizon memory evaluations as well as Qwen2.5 QASC, FaithKV achieves highly significant positive counterfactual content dependence on $\mathcal{D}_B$ with $p < 5\times 10^{-4}$, and remains significant on Qwen3 QASC $\mathcal{D}_B$ at $p=0.010$. Likewise, the dual-view handshake gain $\Delta_b$ over Local-Blind is strongly significant at $p < 5\times 10^{-4}$ across all large-scale multi-hop benchmarks, ranging from $+3.16$ to $+9.23$~F1. Conversely, Table~\ref{tab:app_boot} transparently reflects two statistical boundaries, namely wider confidence intervals on LongMemEval due to its compact frozen test set of $q=60$ questions and non-significant overall $\Delta_d$ on binary StrategyQA at $p=0.141$ and $p=0.337$, corroborating our boundary analysis in Section~\ref{sec:exp_cross}. Head-to-head question-clustered paired bootstrap against pooled baselines at 100~Mbps on Qwen2.5 further confirms highly significant $\mathcal{D}_B$ advantages over both XKV and LCF-X, yielding $+16.12 \pm 3.52$ and $+17.58 \pm 3.45$ on HotpotQA and $+5.19 \pm 2.64$ and $+8.98 \pm 2.52$ on MuSiQue, all at $p < 5\times 10^{-4}$, with overall F1 differences against XKV of $+3.10 \pm 1.85$ at $p=0.001$ on HotpotQA and $-0.37 \pm 1.91$ at $p=0.687$ on MuSiQue.

\begin{table}[h]
\caption{2,000-resample question-clustered Paired Bootstrap 95\% CIs across all 10 Qwen2.5 and Qwen3 runs at 100~Mbps, where Q2.5 and Q3 denote Qwen2.5 and Qwen3, $q$ is source questions, and $n$ is directions. $^\ddagger p < 5\times 10^{-4}$, $^* p \le 0.005$ at 0.005 and 0.001, $^\dagger p = 0.010$, and $^{\text{ns}}$ $p > 0.05$ at 0.141, 0.169, and 0.337.}
\label{tab:app_boot}
\vskip 0.08in
\centering
\small
\setlength{\tabcolsep}{3.5pt}
\begin{tabular}{lrccccc}
\toprule
Model \& Dataset & $q$ ($n$) & Overall ($\pm$CI) & $\mathcal{D}_B$ ($\pm$CI) & $\Delta_d$ (All) & $\Delta_d$ ($\mathcal{D}_B$) & $\Delta_b$ (All) \\
\midrule
\textbf{Q2.5 HotpotQA} & 926 (1,852) & $61.55 \pm 2.16$ & $39.36 \pm 3.07$ & $+11.03 \pm 1.76^\ddagger$ & $+27.50 \pm 3.21^\ddagger$ & $+9.23 \pm 1.61^\ddagger$ \\
\textbf{Q2.5 MuSiQue} & 926 (1,852) & $42.69 \pm 2.08$ & $23.14 \pm 2.36$ & $+5.97 \pm 1.66^\ddagger$ & $+15.30 \pm 2.36^\ddagger$ & $+4.06 \pm 1.62^\ddagger$ \\
\textbf{Q2.5 QASC} & 926 (1,852) & $95.52 \pm 0.97$ & $91.89 \pm 2.13$ & $+4.05 \pm 1.11^\ddagger$ & $+8.41 \pm 2.50^\ddagger$ & $+4.16 \pm 1.13^\ddagger$ \\
\textbf{Q2.5 StrategyQA} & 229 (458) & $75.33 \pm 4.69$ & $92.74 \pm 4.30$ & $+2.18 \pm 2.95^{\text{ns}}$ & $-1.68 \pm 3.17$ & $+3.71 \pm 2.62^*$ \\
\textbf{Q2.5 LongMemEval} & 60 (60) & $21.11 \pm 8.42$ & $23.47 \pm 11.59$ & $+13.00 \pm 9.06^*$ & $+21.28 \pm 12.65^\ddagger$ & $+0.73 \pm 9.24$ \\
\midrule
\textbf{Q3 HotpotQA} & 926 (1,852) & $65.96 \pm 2.02$ & $43.98 \pm 3.01$ & $+10.37 \pm 1.61^\ddagger$ & $+25.07 \pm 3.20^\ddagger$ & $+5.97 \pm 1.39^\ddagger$ \\
\textbf{Q3 MuSiQue} & 926 (1,852) & $46.52 \pm 1.96$ & $22.93 \pm 2.38$ & $+4.12 \pm 1.38^\ddagger$ & $+10.63 \pm 2.28^\ddagger$ & $+3.16 \pm 1.22^\ddagger$ \\
\textbf{Q3 QASC} & 926 (1,852) & $95.14 \pm 1.00$ & $92.19 \pm 2.01$ & $+0.70 \pm 0.97^{\text{ns}}$ & $+2.55 \pm 1.96^\dagger$ & $+0.59 \pm 0.67$ \\
\textbf{Q3 StrategyQA} & 229 (458) & $80.79 \pm 4.26$ & $87.71 \pm 5.60$ & $+1.75 \pm 3.38^{\text{ns}}$ & $-4.47 \pm 4.99$ & $+1.31 \pm 2.07$ \\
\textbf{Q3 LongMemEval} & 60 (60) & $30.01 \pm 9.04$ & $36.74 \pm 12.75$ & $+14.77 \pm 9.76^*$ & $+29.34 \pm 13.38^\ddagger$ & $+4.15 \pm 7.81$ \\
\bottomrule
\end{tabular}
\end{table}

\FloatBarrier
\section{Faithfulness Audits and Generalization}

\subsection{Subset Shortcut Diagnostics and Minimal Factual Intervention}\label{app:shortcut}

Table~\ref{tab:app_shortcut} stratifies Qwen3 results into $\mathcal{D}_A$ and $\mathcal{D}_B$ alongside disjoint-donor scores, directly explaining why pooling and unconstrained mapping baselines can appear competitive in aggregate scores despite failing to transmit on-device facts. On MuSiQue, XKV, LCF-X, and C2C-Adapt inflate $\mathcal{D}_A$ from 54.62 for Edge-Only to 70.06--71.39, yet replacing the device cache with a completely unrelated donor preserves 69.26--71.65 on $\mathcal{D}_A$, confirming that these adapters behave empirically like content-insensitive soft prompts modifying $\mathcal{C}_E(A)$ rather than reading $B$. On QASC, LCF-X and XKV flip only 0.11\% and 0.49\% of predictions under donor swaps, and XKV's donor score on $\mathcal{D}_B$ is already 91.89\%, only $+0.45\%$ below its true-KV score compared with FaithKV's $+2.55\%$. Most starkly, on StrategyQA, XKV and LCF-X degrade $\mathcal{D}_B$ by more than 12 points below Edge-Only, scoring 74.86\% to 75.42\% versus 87.71\% while flipping under 1.4\% of predictions, whereas FaithKV reaches 87.71\% on $\mathcal{D}_B$, gaining $+12.85\%$ over XKV.

\begin{table}[h]
\caption{Subset shortcut diagnostics comparing $\mathcal{D}_A$, $\mathcal{D}_B$, and Donor-KV on Qwen3-0.6B $\to$ 8B at 100~Mbps.}
\label{tab:app_shortcut}
\vskip 0.08in
\centering
\small
\setlength{\tabcolsep}{7pt}
\begin{tabular}{llcccc}
\toprule
Dataset (Qwen3) & Method & Overall (Donor) & $\mathcal{D}_A$ (Donor) & $\mathcal{D}_B$ (Donor) & \texttt{Chg\%} \\
\midrule
\textbf{MuSiQue} & Edge-Only & 34.53 & 54.62 ($n=968$) & 12.68 ($n=863$) & -- \\
 & XKV & 47.75 (47.95) & \textbf{71.39} (71.65) & 24.92 (25.07) & 4.21\% \\
 & LCF-X & 46.51 (46.72) & \textbf{70.09} (70.40) & 23.67 (23.75) & 4.59\% \\
 & C2C-Adapt & 46.09 (45.44) & 70.06 (69.26) & 22.34 (21.74) & 12.47\% \\
 & \textbf{FaithKV} & 46.52 (42.39) & 68.44 (70.02) & 22.93 (12.30, \textbf{$+10.63$}) & \textbf{47.3\%} \\
\midrule
\textbf{QASC} & Edge-Only & 93.20 & 97.19 ($n=748$) & 89.34 ($n=666$) & -- \\
 & XKV & 96.49 (96.27) & \textbf{99.73} (99.60) & 92.34 (91.89) & \textbf{0.49\%} \\
 & LCF-X & 95.46 (95.46) & \textbf{99.33} (99.33) & 90.09 (89.94) & \textbf{0.11\%} \\
 & C2C-Adapt & 94.82 (94.33) & \textbf{99.73} (99.73) & 90.09 (88.44) & 1.03\% \\
 & \textbf{FaithKV} & 95.14 (94.44) & 98.66 (99.06) & \textbf{92.19} (89.64, \textbf{$+2.55$}) & \textbf{4.8\%} \\
\midrule
\textbf{StrategyQA} & Edge-Only & 77.07 & 95.35 ($n=43$) & 87.71 ($n=179$) & -- \\
 & XKV & 83.84 (84.06) & 88.37 (88.37) & 74.86 (74.86) & \textbf{0.66\%} \\
 & LCF-X & 83.19 (83.19) & 90.70 (90.70) & 75.42 (75.42) & \textbf{1.31\%} \\
 & C2C-Adapt & 85.59 (86.03) & 93.02 (95.35) & 83.24 (83.24) & 5.24\% \\
 & \textbf{FaithKV} & 80.79 (79.04) & 93.02 (97.67) & \textbf{87.71} ($+12.85$ vs.\ XKV) & \textbf{13.1\%} \\
\bottomrule
\end{tabular}
\end{table}

\paragraph{Minimal Factual Intervention.}
To test content dependence beyond disjoint-donor topic shifts, we construct 200 paired factual intervention examples on Qwen2.5 HotpotQA $\mathcal{D}_B$ where only the target answer entity inside $B$ is replaced by a same-type entity while $A$, $Q$, and all surrounding context remain fixed, paired with a distractor-only swap control modifying an unrelated chunk in $B$. In Table~\ref{tab:app_factual}, Orig EM and Swap-New EM use strict exact match, whereas Both@0.5 and Follow@0.5 use token-F1 threshold $\text{F1} \ge 0.5$ to measure partial-span factual tracking. Specifically, Both@0.5 is the fraction of all 200 pairs satisfying both $\text{F1}_{\text{orig}} \ge 0.5$ and $\text{F1}_{\text{swap-new}} \ge 0.5$, and Follow@0.5 is the conditional fraction of originally F1-correct pairs that also satisfy $\text{F1}_{\text{swap-new}} \ge 0.5$, corresponding to 13/200 and 13/90 for online FaithKV and 28/200 and 28/131 for Oracle-KV. Under entity swaps, XKV scores 0.0\% new-target EM and 0.0\% Follow@0.5 while retaining its original-answer F1 from 21.33 to 20.68. By contrast, online FaithKV suppresses the stale answer from 41.52 to 10.82 with a 63.5\% prediction flip rate, reaching 7.23 new-target F1, 4.5\% new-target EM, and 14.4\% Follow@0.5, while Oracle-KV further reaches 16.44 new-target F1, 12.0\% new-target EM, 21.4\% Follow@0.5, and 86.0\% stability under distractor-only edits.

\begin{table}[h]
\caption{Minimal factual intervention on 200 paired Qwen2.5 HotpotQA $\mathcal{D}_B$ queries. Orig and Swap-New report F1 alongside strict EM, Swap-Old evaluates post-swap predictions against the stale answer, Both@0.5 is the fraction of all 200 pairs with both $\text{F1}_{\text{orig}} \ge 0.5$ and $\text{F1}_{\text{swap-new}} \ge 0.5$, Follow@0.5 is the conditional rate of $\text{F1}_{\text{swap-new}} \ge 0.5$ among pairs with $\text{F1}_{\text{orig}} \ge 0.5$, and Dist Stab\% is exact prediction stability under distractor-only edits.}
\label{tab:app_factual}
\vskip 0.08in
\centering
\small
\setlength{\tabcolsep}{3.5pt}
\resizebox{\textwidth}{!}{%
\begin{tabular}{lccccccc}
\toprule
Method & Orig F1 (EM) & Swap-New F1 (EM) & Swap-Old F1 & Both@0.5 & Follow@0.5 & Swap Chg\% & Dist F1 (Stab\%) \\
\midrule
Edge-Only & 17.16 (8.5) & 0.05 (0.0) & 17.16 & 0.0\% & 0.0\% & 0.0\% & 17.16 (100.0\%) \\
XKV & 21.33 (9.5) & 0.25 (0.0) & 20.68 & 0.0\% & 0.0\% & 6.5\% & 21.52 (96.5\%) \\
\textbf{FaithKV (100M)} & \textbf{41.52 (26.0)} & \textbf{7.23 (4.5)} & \textbf{10.82} & \textbf{6.5\%} & \textbf{14.4\%} & \textbf{63.5\%} & 39.98 (68.0\%) \\
\textit{Oracle-KV (4L INT4)} & \textit{56.83 (34.0)} & \textit{16.44 (12.0)} & \textit{11.11} & \textit{14.0\%} & \textit{21.4\%} & \textit{74.0\%} & \textit{55.44 (86.0\%)} \\
\bottomrule
\end{tabular}%
}
\end{table}

\subsection{Generalization Across Model Families on Llama-3.2-1B $\to$ 3B}\label{app:llama3}

Table~\ref{tab:app_llama3} reports all 20 evaluations across model families on Llama-3.2-1B-Instruct $\to$ Llama-3.2-3B-Instruct, which uses scaled RoPE without QKV bias or QK-Norm, demonstrating that both baseline faithfulness collapse and FaithKV's remedies hold independently of the Qwen family. Across the 15 baseline runs, 13 exhibit absolute $\Delta_d$ below one point on $\mathcal{D}_B$, scoring $+0.06$, $+0.25$, and $-0.31$ on HotpotQA, $-0.07$, $+0.01$, and $-0.05$ on MuSiQue, and under 1\% prediction flips on QASC and StrategyQA, while C2C-Adapt still consumes 6.5 to 16~MiB and drops sharply to 11.86\% on QASC and 1.12\% on StrategyQA $\mathcal{D}_B$. In contrast, among non-oracle methods, online FaithKV achieves the highest HotpotQA Overall at 63.65 and $\mathcal{D}_B$ at 38.20 with $\Delta_d = +15.93$ at 109~KiB, with FaithKV Oracle-k reaching 38.44 and $\Delta_d = +16.17$ at 113~KiB. On MuSiQue, FaithKV preserves a strict monotonic $\mathcal{D}_B$ ladder from Donor-KV at 12.36 to Local-Blind at 14.65, online FaithKV at 18.21 with $\Delta_d = +5.85$, FaithKV Oracle-k at 21.81 with $\Delta_d = +9.45$, and Oracle-KV at 30.76. On QASC, online FaithKV attains 88.74\% $\mathcal{D}_B$ with $\Delta_d = +1.20\%$ at 41~KiB, while FaithKV Oracle-k reaches 89.64\% with $\Delta_d = +2.10\%$ using 34~KiB, approximately one third of XKV's communication volume, and nearly matches Oracle-KV at 89.94\%. On LongMemEval, entropy routing lifts $\mathcal{D}_B$ to 20.99 with $\Delta_d = +20.99$, even exceeding Oracle-KV at 17.48 by skipping noisy offloads when the device model is confident. Finally, StrategyQA exhibits the same binary prior boundary observed on Qwen, where Donor-KV already saturates at 97.77\% on $\mathcal{D}_B$, yet FaithKV still maintains 95.53\% $\mathcal{D}_B$ accuracy versus 71.51\% to 74.30\% for LCF-X and XKV.

\begin{table}[h]
\caption{Complete 20-run evaluation across model families and faithfulness audit on Llama-3.2-1B-Instruct $\to$ 3B-Instruct, where Chg and Rec denote donor-swap flip rate \texttt{Chg\%} and gold chunk recall, respectively.}
\label{tab:app_llama3}
\vskip 0.08in
\centering
\small
\setlength{\tabcolsep}{4.5pt}
\begin{tabular}{llccccc}
\toprule
Dataset ($n$) & Method & Overall & $\mathcal{D}_B$ (Donor) & $\Delta_d$ ($\mathcal{D}_B$) & \texttt{Chg\%} / Rec & Wire (KiB) \\
\midrule
\textbf{HotpotQA} & Edge-Only & 44.92 & 16.64 & -- & -- & 0 \\
($1,852$) & XKV & 60.41 & 29.00 & \textbf{$+0.06$} & Chg 2.4\% & 96 \\
 & LCF-X & 60.88 & 28.04 & \textbf{$+0.25$} & Chg 2.4\% & 32 \\
 & C2C-Adapt & 58.00 & 23.08 & \textbf{$-0.31$} & Chg 4.5\% & 16,361 \\
 & \textbf{FaithKV} & \textbf{63.65} & 38.20 (22.27) & \textbf{$+15.93$} & Rec \textbf{57.8\%} & \textbf{109} \\
 & FaithKV (Oracle-k) & 63.47 & \textbf{38.44} (22.27) & \textbf{$+16.17$} & Rec 56.0\% & 113 \\
 & \textit{Oracle-KV / Oracle-Text} & \textit{67.99 / 75.96} & \textit{48.25 / 73.91} & \textit{$+25.98$} & \textit{100\%} & \textit{109 / Text} \\
\midrule
\textbf{MuSiQue} & Edge-Only & 21.27 & 9.38 & -- & -- & 0 \\
($1,852$) & XKV & 49.06$^\dagger$ & 27.66$^\dagger$ & \textbf{$-0.07$} & Chg 2.4\% & 96 \\
 & LCF-X & 46.83$^\dagger$ & 24.66$^\dagger$ & \textbf{$+0.01$} & Chg 4.4\% & 32 \\
 & C2C-Adapt & 43.44 & 20.25 & \textbf{$-0.05$} & Chg 9.0\% & 16,384 \\
 & \textbf{FaithKV} & 43.37 & 18.21 (12.36) & \textbf{$+5.85$} & Rec 25.9\% & \textbf{108} \\
 & FaithKV (Oracle-k) & \textbf{45.40} & \textbf{21.81} (12.36) & \textbf{$+9.45$} & Rec \textbf{49.1\%} & 299 \\
 & \textit{Oracle-KV / Oracle-Text} & \textit{49.23 / 52.03} & \textit{30.76 / 53.92} & \textit{$+18.40$} & \textit{100\%} & \textit{282 / Text} \\
\midrule
\textbf{QASC} & Edge-Only & 88.66\% & 86.49\% & -- & -- & 0 \\
($1,852$) & XKV & 93.84\%$^\dagger$ & 87.39\% & \textbf{$+0.30\%$} & Chg 0.3\% & 96 \\
 & LCF-X & 92.17\%$^\dagger$ & 84.38\% & \textbf{$+0.30\%$} & Chg 0.4\% & 32 \\
 & C2C-Adapt & 10.96\% & 11.86\% & \textbf{$-0.45\%$} & Chg 0.9\% & 6,652 \\
 & \textbf{FaithKV} & 91.14\% & 88.74\% (87.54\%) & \textbf{$+1.20\%$} & Rec \textbf{99.0\%} & 41 \\
 & FaithKV (Oracle-k) & \textbf{91.41\%} & \textbf{89.64\%} (87.54\%) & \textbf{$+2.10\%$} & Rec 96.3\% & \textbf{34} \\
 & \textit{Oracle-KV / Oracle-Text} & \textit{91.63\% / 94.55\%} & \textit{89.94\% / 94.74\%} & \textit{$+2.40\%$} & \textit{100\%} & \textit{31 / Text} \\
\midrule
\textbf{LongMemEval} & Edge-Only & 2.56 & 0.87 & -- & -- & 0 \\
($60$) & XKV & 15.45 & 13.74 & \textbf{$0.00$} & Chg 13.3\% & 96 \\
 & LCF-X & 7.39 & 9.65 & $+2.63$ & Chg 10.0\% & 32 \\
 & C2C-Adapt & 6.77 & 7.96 & \textbf{$-1.32$} & Chg 13.3\% & 16,384 \\
 & \textbf{FaithKV} & 8.62 & 13.09 (0.00) & \textbf{$+13.09$} & Rec \textbf{66.7\%} & 225 \\
 & FaithKV (Oracle-k) & 8.62 & 13.09 (0.00) & \textbf{$+13.09$} & Rec 65.0\% & 222 \\
 & \textbf{FaithKV (Routed)} & \textbf{13.62} & \textbf{20.99} (0.00) & \textbf{$+20.99$} & -- & \textbf{217} \\
 & \textit{Oracle-KV / Oracle-Text} & \textit{11.29 / 60.75} & \textit{17.48 / 75.90} & \textit{$+17.48$} & \textit{100\%} & \textit{211 / Text} \\
\midrule
\textbf{StrategyQA} & Edge-Only & 70.31\% & 97.21\% & -- & -- & 0 \\
($458$) & XKV & 79.69\%$^\dagger$ & 74.30\% & \textbf{$-0.56\%$} & Chg 0.7\% & 96 \\
 & LCF-X & 77.95\%$^\dagger$ & 71.51\% & \textbf{$0.00\%$} & Chg 0.7\% & 32 \\
 & C2C-Adapt & 47.60\% & 1.12\% & \textbf{$0.00\%$} & Chg 0.0\% & 8,548 \\
 & \textbf{FaithKV} & 65.72\% & \textbf{95.53\%} (97.77\%) & $-2.23\%$ & Rec \textbf{92.7\%} & 58 \\
 & FaithKV (Oracle-k) & 66.59\% & 94.97\% (97.77\%) & $-2.79\%$ & Rec 89.8\% & \textbf{51} \\
 & \textit{Oracle-KV / Oracle-Text} & \textit{66.81\% / 75.98\%} & \textit{94.41\% / 97.21\%} & \textit{$-3.35\%$} & \textit{100\%} & \textit{48 / Text} \\
\bottomrule
\end{tabular}
\end{table}

\subsection{Zero-Shot Cross-Dataset Generalization}\label{app:zeroshot}

To test whether FaithKV generalizes beyond its training task rather than memorizing dataset-specific templates, we evaluate the entire frozen Qwen2.5-0.5B $\to$ 3B FaithKV pipeline trained solely on HotpotQA in a strict zero-shot setting on MuSiQue, a 2--4-hop compositional QA benchmark with 70.4 average on-device chunks, and LongMemEval, a long-horizon personal conversational memory benchmark. All components, including the edge query generator, device key projector, ridge-calibrated manifold translator, calibration statistics, and default 100~Mbps inference hyperparameters, are reused verbatim with zero target-domain samples, recalibration, or tuning. Table~\ref{tab:app_zeroshot} compares zero-shot transfer directly against in-domain trained FaithKV from Table~\ref{tab:main_q25}. On MuSiQue, zero-shot transfer reaches 41.50 Overall and 24.63 $\mathcal{D}_B$ F1 with $\Delta_d = +15.89$ and a 64.0\% donor-swap flip rate at 57.4~KiB, slightly exceeding in-domain $\mathcal{D}_B$ at 23.14 and surpassing all in-domain KV baselines. Even more strikingly, on low-resource LongMemEval with only 138 in-domain training samples, zero-shot transfer from HotpotQA lifts Overall F1 from 21.11 to 30.10 and $\mathcal{D}_B$ F1 from 23.47 to 39.69 with $\Delta_d = +33.99$ and an 88.3\% flip rate while cutting wire traffic by 28\% from 94.1 to 67.9~KiB. These results confirm that ridge-anchored, native-projection subspace locking learns a general cross-model KV semantic interface that transfers cleanly across tasks and mitigates low-resource cold start.

\begin{table}[h]
\caption{Zero-shot cross-dataset transfer of the entire frozen HotpotQA-trained FaithKV pipeline on Qwen2.5-0.5B $\to$ 3B at 100~Mbps to MuSiQue and LongMemEval without any target-domain training, compared against in-domain training.}
\label{tab:app_zeroshot}
\vskip 0.08in
\centering
\small
\setlength{\tabcolsep}{5pt}
\begin{tabular}{llccccc}
\toprule
Target Benchmark & Setting & Overall F1 & $\mathcal{D}_B$ F1 & $\Delta_d$ (All / $\mathcal{D}_B$) & \texttt{Chg\%} & Wire (KiB) \\
\midrule
\textbf{MuSiQue} ($n=1,852$) & In-domain FaithKV & \textbf{42.69} & 23.14 & $+5.98$ / $+15.30$ & -- & 60.2 \\
 & \textbf{Zero-Shot (from HotpotQA)} & 41.50 & \textbf{24.63} & \textbf{$+7.73$ / $+15.89$} & \textbf{64.0\%} & \textbf{57.4} \\
\midrule
\textbf{LongMemEval} ($n=60$) & In-domain FaithKV (138 train) & 21.11 & 23.47 & $+13.00$ / $+21.28$ & -- & 94.1 \\
 & \textbf{Zero-Shot (from HotpotQA)} & \textbf{30.10} & \textbf{39.69} & \textbf{$+22.70$ / $+33.99$} & \textbf{88.3\%} & \textbf{67.9} \\
\bottomrule
\end{tabular}
\end{table}

\FloatBarrier
\section{Additional Ablations, Mechanism Controls, and Baseline Controls}\label{app:ablation_figs}

\subsection{Donor-Loss and Clean-Input Baseline Controls}
To directly isolate architectural geometry from the anti-shortcut training objective, we additionally retrained both XKV and LCF-X from scratch on Qwen2.5-0.5B $\to$ 3B HotpotQA under their exact Table~\ref{tab:main_q25} hyperparameters, namely 1,400 steps, effective batch size 32, AdamW with learning rate $10^{-4}$, gate-temperature annealing from 1.0 to 0.5, and full-dev NLL checkpoint selection, while augmenting their NLL objective with FaithKV's exact donor-contrastive margin loss $\mathcal{L}_{\mathrm{margin}}$ using margin $\delta=0.50$ and weight $\lambda_d=0.25$ against disjoint-question donor caches. Across all 1,400 steps, both adapters remained unable to separate true and donor caches, yielding near-zero full-dev NLL gaps of $-0.0001$ for XKV and $+0.0003$ for LCF-X. On the 1,852-direction test split, XKV with $\mathcal{L}_{\mathrm{margin}}$ scored 58.05 Overall and 23.20 $\mathcal{D}_B$ F1 versus 58.16 and 23.11 under donor swaps, giving Overall $\Delta_d = -0.12$, $\mathcal{D}_B$ $\Delta_d = +0.10$, and a 3.24\% flip rate, while LCF-X with $\mathcal{L}_{\mathrm{margin}}$ scored 56.92 Overall and 21.26 $\mathcal{D}_B$ F1 versus 57.06 and 21.24 under donor swaps, giving Overall $\Delta_d = -0.14$, $\mathcal{D}_B$ $\Delta_d = +0.02$, and a 3.24\% flip rate. These controlled runs confirm that adding $\mathcal{L}_{\mathrm{margin}}$ alone cannot rescue pooling-and-residual-fusion baselines from faithfulness collapse. To further isolate retrieval noise from translation architecture, we retrained XKV and LCF-X from scratch on HotpotQA using 100\% oracle gold support chunks with all distractors removed, shrinking mean device context from 1,634.3 tokens to 53.6 tokens. Even on perfectly clean gold inputs, OracleChunks + XKV scored 58.37 Overall and 23.73 $\mathcal{D}_B$ F1 versus 58.45 and 23.85 under donor swaps with $\Delta_d = -0.12$ and 2.92\% flip rate, while OracleChunks + LCF-X scored 57.06 Overall and 21.35 $\mathcal{D}_B$ F1 versus 56.80 and 21.00 under donor swaps with $\Delta_d = +0.35$ and 3.51\% flip rate, indicating that removing retrieval noise alone is insufficient to prevent collapse in the evaluated pooling-based baselines.

\subsection{Layer-Wise KV Alignment and Additional Ablation Plots}
\begin{figure}[h]
  \centering
  \includegraphics[width=0.49\textwidth]{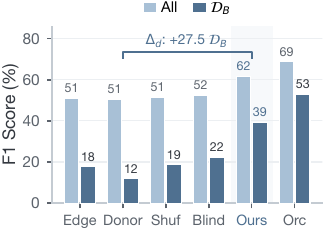}\hfill
  \includegraphics[width=0.49\textwidth]{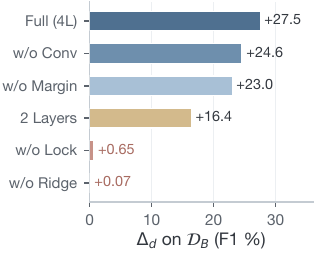}
  \caption{Additional ablation visualizations on HotpotQA. \textbf{Left:} causal handshake ablation ladder. \textbf{Right:} translator component ablation measured by $\Delta_d$ on $\mathcal{D}_B$.}
  \label{fig:abl_trans}
\end{figure}

Figure~\ref{fig:abl_trans} visualizes the HotpotQA handshake ablation ladder and the translator component ablation $\Delta_d$ breakdown reported in Table~\ref{tab:ablation}. Table~\ref{tab:app_align} further measures layer-averaged KV alignment on 100 held-out HotpotQA evidence spans for the mechanism controls in Table~\ref{tab:ablation}, showing that Random Frozen Projection yields near-zero cosine alignment at 0.0132 and 0.0000 while Ridge + Direct KV achieves higher raw MSE alignment yet lower downstream $\Delta_d$ than Full FaithKV, demonstrating the regularizing role of frozen native RMSNorm and shared hidden states.

\begin{table}[h]
\caption{Layer-averaged KV representation alignment on 100 held-out Qwen2.5 HotpotQA evidence spans alongside downstream $\mathcal{D}_B$ $\Delta_d$ from Table~\ref{tab:ablation}.}
\label{tab:app_align}
\vskip 0.08in
\centering
\small
\setlength{\tabcolsep}{6pt}
\begin{tabular}{lccccc}
\toprule
Translator Variant & Key Cos $\uparrow$ & Val Cos $\uparrow$ & Key Rel-NMSE $\downarrow$ & Val Rel-NMSE $\downarrow$ & $\Delta_d$ ($\mathcal{D}_B$) \\
\midrule
\textbf{Full FaithKV (Frozen Native)} & 0.7964 & 0.4444 & 0.1368 & 1.0666 & \textbf{+27.50} \\
Trainable Native Projection & 0.7675 & 0.3838 & 0.1654 & 1.3154 & +24.18 \\
Ridge + Direct KV & \textbf{0.9201} & \textbf{0.6593} & \textbf{0.0361} & \textbf{0.6089} & +21.73 \\
Random Frozen Projection & 0.0132 & 0.0000 & 1.0691 & 1.9847 & \textbf{+0.89} \\
\bottomrule
\end{tabular}
\end{table}

\FloatBarrier
\section{System Efficiency, Pareto Sweeps, and Plaintext References}\label{app:sys}

\subsection{Zero-Retraining Bandwidth-Adaptive Pareto Sweep}
Table~\ref{tab:app_pareto} provides raw measurements behind Figure~\ref{fig:pareto}. Without any retraining, our inference-time bandwidth selector smoothly trades payload against accuracy across a 2 to 500~Mbps link sweep. On Qwen2.5 MuSiQue, mean uploaded chunks expand monotonically from 1.00 to 3.00, scaling wire payload from 25.91 to 60.15~KiB while lifting recall from 21.29\% to 47.74\% and $\mathcal{D}_B$ F1 from 21.92 to 25.61. On Qwen2.5 HotpotQA, 25~Mbps forms a clear Pareto sweet spot using 1.24 chunks, 30.32~KiB, and 9.93~ms TX, peaking at 61.97 Overall and 40.20 $\mathcal{D}_B$ F1, because uploading fewer secondary chunks avoids injecting distractor noise while retaining top-ranked evidence. On Qwen3 HotpotQA and MuSiQue, scaling from 100 to 500~Mbps unlocks 2.04 to 2.31 chunks and lifts $\mathcal{D}_B$ F1 from 43.96 to 46.96 and from 22.93 to 27.71 with 5.5 to 5.6~ms TX.

\begin{table}[h]
\caption{Zero-retraining bandwidth-adaptive Pareto sweep raw data from 2 to 500~Mbps across Qwen2.5, denoted Q2.5, and Qwen3, denoted Q3, where TX denotes wireless transmission latency. Both Table~\ref{tab:app_pareto} and Table~\ref{tab:app_handshake_text} execute batch-size-1 online greedy inference, differing by 0.05 to 0.13~F1 from the main evaluation runs in Tables~\ref{tab:main_q25}, \ref{tab:app_q25}, \ref{tab:app_boot}, and~\ref{tab:app_zeroshot}. Table~\ref{tab:app_pareto} computes inline phrase-flag $\mathcal{D}_B'$ during sweeping, whereas all main, bootstrap, zero-shot, and Table~\ref{tab:app_handshake_text} results use the canonical precomputed subset table, where Q2.5 MuSiQue 100~Mbps $\mathcal{D}_B$ is 23.14 in main evaluation and 23.25 in batch-size-1 evaluation rather than 25.61.}
\label{tab:app_pareto}
\vskip 0.08in
\centering
\small
\setlength{\tabcolsep}{6pt}
\begin{tabular}{llcccccc}
\toprule
Model \& Dataset & Bandwidth & Chunks & Recall & Wire (KiB) & TX (ms) & Overall EM / F1 & $\mathcal{D}_B'$ F1 \\
\midrule
\textbf{Q2.5 HotpotQA} & 2 Mbps & 1.00 & 59.61\% & 26.75 & 109.56 & 47.52 / 61.52 & 38.08 \\
 & 5 Mbps & 1.00 & 59.61\% & 26.75 & 43.83 & 47.52 / 61.52 & 38.08 \\
 & 10 Mbps & 1.01 & 59.98\% & 26.85 & 21.99 & 47.52 / 61.57 & 38.22 \\
 & \textbf{25 Mbps (Peak)} & \textbf{1.24} & \textbf{65.52\%} & \textbf{30.32} & \textbf{9.93} & \textbf{47.73 / 61.97} & \textbf{40.20} \\
 & 50 Mbps & 1.73 & 73.77\% & 39.33 & 6.44 & 47.30 / 61.79 & 39.79 \\
 & 100 Mbps & 2.42 & 81.16\% & 53.69 & 4.40 & 46.60 / 61.42 & 39.38 \\
\midrule
\textbf{Q2.5 MuSiQue} & 2 Mbps & 1.00 & 21.29\% & 25.91 & 106.13 & 31.10 / 41.01 & 21.92 \\
 & 5 Mbps & 1.00 & 21.36\% & 25.92 & 42.47 & 31.10 / 40.99 & 21.92 \\
 & 10 Mbps & 1.04 & 22.37\% & 26.19 & 21.46 & 31.26 / 41.15 & 22.01 \\
 & 25 Mbps & 1.37 & 29.33\% & 30.46 & 9.98 & 31.75 / 41.59 & 22.44 \\
 & 50 Mbps & 2.10 & 39.74\% & 42.53 & 6.97 & 32.24 / 42.39 & 24.49 \\
 & \textbf{100 Mbps} & \textbf{3.00} & \textbf{47.74\%} & \textbf{60.15} & \textbf{4.93} & \textbf{32.13 / 42.64} & \textbf{25.61} \\
\midrule
\textbf{Q3 HotpotQA} & 2--25 Mbps & 1.00 & 58.01\% & 189.2 & 62--775 & 50.54 / 65.96 & 43.85 \\
 & 50 Mbps & 1.00 & 58.07\% & 189.2 & 31.0 & 50.54 / 65.96 & 43.85 \\
 & 100 Mbps & 1.03 & 58.81\% & 191.6 & 15.7 & 50.49 / 65.99 & 43.96 \\
 & 300 Mbps & 1.53 & 69.96\% & 258.9 & 7.07 & 50.76 / 66.34 & 45.65 \\
 & \textbf{500 Mbps} & \textbf{2.04} & \textbf{76.42\%} & \textbf{337.4} & \textbf{5.53} & \textbf{50.86 / 66.89} & \textbf{46.96} \\
\midrule
\textbf{Q3 MuSiQue} & 100 Mbps & 1.00 & 20.46\% & 193.6 & 15.9 & 35.10 / 46.52 & 22.93 \\
 & 300 Mbps & 1.64 & 33.94\% & 251.1 & 6.86 & 35.15 / 46.55 & 26.43 \\
 & \textbf{500 Mbps} & \textbf{2.31} & \textbf{41.98\%} & \textbf{339.7} & \textbf{5.57} & \textbf{36.18 / 47.78} & \textbf{27.71} \\
\midrule
\textbf{Q3 LongMemEval} & 100 Mbps & 1.00 & 71.67\% & 450.3 & 36.9 & 13.33 / 30.01 & 36.74 \\
 & \textbf{300 Mbps} & 1.12 & 75.00\% & 482.3 & 13.17 & \textbf{15.00 / 31.10} & \textbf{36.96} \\
 & 500 Mbps & \textbf{1.28} & \textbf{80.00\%} & 546.8 & \textbf{8.96} & 15.00 / 30.74 & 35.64 \\
\bottomrule
\end{tabular}
\end{table}

\subsection{End-to-End Latency Measurements and Plaintext Reference}
Table~\ref{tab:app_t2t} provides raw end-to-end timings behind Figure~\ref{fig:sys}. Measured on the same server GPU, T2T-Blind requires 1.19 to 1.99~s of serial autoregressive on-device decoding yet loses fine-grained entities at 4.36 to 5.82~F1 on LongMemEval, while T2T-Q-Guided still incurs 195 to 802~ms and can fall below Edge-Only on HotpotQA and StrategyQA due to small-model summary hallucinations.

\begin{table}[h]
\caption{End-to-end wall-clock latency breakdown and accuracy on Qwen2.5, denoted Q2.5, and Qwen3, denoted Q3. Accuracy metrics are taken from the corresponding main evaluation runs, whereas wall-clock latency is independently measured in BF16 with batch size 1 across the full test split on a single NVIDIA L40 GPU under identical checkpoints and decoding settings. T2T rows report measured on-device summary generation plus edge answering, whereas FaithKV rows report measured full collaborative compute covering handshake, selection, INT4 packing, translation, and edge decoding plus analytical simulated-link wireless TX latency at 100~Mbps on Q2.5 and 500~Mbps on Q3.}
\label{tab:app_t2t}
\vskip 0.08in
\centering
\small
\setlength{\tabcolsep}{4pt}
\begin{tabular}{llccccc}
\toprule
Model \& Dataset & Method & Overall (F1/Acc) & $\mathcal{D}_B$ & Dev / Comp (ms) & Edge / TX (ms) & Total E2E (ms) \\
\midrule
\multicolumn{7}{l}{\textit{End-to-End Head-to-Head Comparison (T2T-Blind, T2T-Q-Guided, and FaithKV)}} \\
\midrule
\textbf{Q2.5 HotpotQA} & T2T-Blind & 44.58 & 17.89 & 1,400.4 & 130.1 & 1,530.5 \\
($n=1,852$) & T2T-Q-Guided & 39.22 & 28.14 & 554.1 & 122.0 & 676.0 \\
 & \textbf{FaithKV (100M)} & \textbf{61.55} & \textbf{39.36} & 173.7 & 4.4 & \textbf{178.1} \\
\midrule
\textbf{Q2.5 MuSiQue} & T2T-Blind & 26.87 & 12.92 & 1,418.4 & 175.8 & 1,594.2 \\
($n=1,852$) & T2T-Q-Guided & 19.55 & 14.92 & 566.4 & 144.1 & 710.5 \\
 & \textbf{FaithKV (100M)} & \textbf{42.69} & \textbf{23.14} & 183.0 & 4.9 & \textbf{188.0} \\
\midrule
\textbf{Q3 HotpotQA} & T2T-Blind & 51.01 & 23.78 & 1,896.9 & 215.3 & 2,112.2 \\
($n=1,852$) & T2T-Q-Guided & 47.50 & 32.79 & 490.5 & 183.4 & 673.9 \\
 & \textbf{FaithKV (500M)} & \textbf{66.89} & \textbf{46.96} & 241.5 & 5.5 & \textbf{247.1} \\
\midrule
\textbf{Q3 LongMemEval} & T2T-Blind & 5.82 & 2.37 & 1,554.3 & 401.9 & 1,956.1 \\
($n=60$) & T2T-Q-Guided & 36.01 & 43.10 & 667.6 & 296.5 & 964.2 \\
 & \textbf{FaithKV (500M)} & 30.74 & 35.64 & 375.2 & 9.0 & \textbf{384.1} \\
\midrule
\multicolumn{7}{l}{\textit{Additional T2T-Only Reference Timings}} \\
\midrule
\textbf{Q2.5 QASC} & T2T-Blind & 86.29\% & 80.33\% & 1,311.1 & 45.8 & 1,356.9 \\
($n=1,852$) & T2T-Q-Guided & 71.33\% & 69.22\% & 705.4 & 45.6 & 751.0 \\
\midrule
\textbf{Q2.5 StrategyQA} & T2T-Blind & 65.28\% & 98.32\% & 1,385.8 & 45.8 & 1,431.6 \\
($n=458$) & T2T-Q-Guided & 59.39\% & 97.77\% & 232.5 & 45.7 & 278.2 \\
\midrule
\textbf{Q2.5 LongMemEval} & T2T-Blind & 4.36 & 2.89 & 1,194.9 & 225.8 & 1,420.7 \\
($n=60$) & T2T-Q-Guided & 11.17 & 12.02 & 802.3 & 245.7 & 1,048.0 \\
\midrule
\textbf{Q3 StrategyQA} & T2T-Blind & 78.38\% & 89.94\% & 1,990.2 & 66.0 & 2,056.2 \\
($n=458$) & T2T-Q-Guided & 75.33\% & 92.18\% & 195.5 & 62.8 & 258.3 \\
\bottomrule
\end{tabular}
\end{table}

\paragraph{Latency Timing Protocol.}
All wall-clock compute timings in Figure~\ref{fig:sys} and Table~\ref{tab:app_t2t} are measured in BF16 with batch size 1 across the complete test split on a single NVIDIA L40 GPU using Python \texttt{time.perf\_counter()} after model loading, with greedy decoding capped at 32 tokens for open-ended QA and 4 tokens for multiple-choice or binary tasks, while T2T summary generation averages 15 to 96 tokens on device. For FaithKV, total end-to-end latency sums the measured collaborative inference call covering edge query generation, device probing, bandwidth-aware chunk selection, INT4 packing and unpacking, edge translation, and edge answer decoding with the analytical wireless transmission time $\text{TX} = 8 \times \text{wire\_bytes} / r$ under simulated link bandwidth $r$ of 100~Mbps for Qwen2.5 and 500~Mbps for Qwen3. We explicitly distinguish this simulated-link end-to-end estimate from real-world mobile radio measurements. Table~\ref{tab:app_handshake_text} additionally reports the retrieval-matched plaintext reference Handshake-Text on Qwen2.5 at 100~Mbps using the exact same Dual-View Handshake chunks uploaded as raw text for edge prefill, quantifying the gap between sparse 4-bit KV translation and plaintext prefill under identical retrieval.

\begin{table}[h]
\caption{Retrieval-matched plaintext reference and performance gap decomposition on Qwen2.5-0.5B $\rightarrow$ 3B at 100 Mbps. All methods are evaluated on the full test splits ($n=1{,}852$ each) using batch-size-one online inference and the same precomputed $\mathcal{D}_B$ subset, reporting overall EM/F1, $\mathcal{D}_B$ F1, wire volume (KiB), edge prefill latency, and total end-to-end latency.}
\label{tab:app_handshake_text}
\vskip 0.08in
\centering
\small
\setlength{\tabcolsep}{4.5pt}
\begin{tabular}{llccccc}
\toprule
Dataset ($n=1,852$) & Method & Overall EM / F1 & $\mathcal{D}_B$ F1 & Wire (KiB) & Edge Prefill (ms) & Total E2E (ms) \\
\midrule
\textbf{HotpotQA} & \textbf{FaithKV (INT4 KV)} & 46.60 / 61.42 & 39.22 & 53.69 & \textbf{0.0} & 178.8 \\
 & Handshake-Text (Plaintext) & 53.08 / 67.12 & 60.28 & 3.38 & 23.2 & 137.1 \\
 & \textit{Oracle-Text (Ceiling)} & \textit{59.72 / 75.02} & \textit{73.08} & \textit{0.21} & \textit{23.3} & \textit{136.8} \\
\midrule
\textbf{MuSiQue} & \textbf{FaithKV (INT4 KV)} & 32.13 / 42.64 & 23.25 & 60.15 & \textbf{0.0} & 185.0 \\
 & Handshake-Text (Plaintext) & 34.34 / 43.94 & 35.71 & 3.43 & 22.9 & 154.3 \\
 & \textit{Oracle-Text (Ceiling)} & \textit{46.33 / 58.64} & \textit{60.01} & \textit{0.56} & \textit{23.0} & \textit{148.7} \\
\bottomrule
\end{tabular}
\end{table}

\FloatBarrier
\section{Limitations, Future Work, and Use of Large Language Models}

\subsection{Limitations and Future Work}\label{app:limitations}

Five boundaries of FaithKV merit further study. First, FaithKV currently targets same-family heterogeneous models that share a tokenizer vocabulary to enable exact token-aligned closed-form ridge calibration, so extending manifold-locked translation to cross-vocabulary model pairs remains an open challenge. Second, on binary reasoning tasks with strong class priors such as StrategyQA, single-bit answer supervision provides a lower signal-to-noise ratio for enforcing counterfactual content dependence than open-ended extractive generation. Third, while Appendix~\ref{app:zeroshot} demonstrates promising zero-shot transfer from rich multi-hop QA to low-resource conversational memory, systematic multi-task pretraining of universal cross-model KV translators across diverse domains remains an important next step. Fourth, our latency comparison measures simulated-link end-to-end wall-clock runtime on a single server GPU rather than real-world mobile hardware latency, wireless NIC jitter, and battery energy consumption, which we leave to future deployment work. Fifth, transmitted KV caches retain semantic information from private history $B$ by design so that the edge model can faithfully recover factual content, meaning FaithKV operates under a trusted-edge collaborative model for bandwidth-efficient inference rather than providing formal cryptographic privacy guarantees.

\subsection{Use of Large Language Models}\label{app:llm}

During the preparation of this manuscript, the authors utilized a large language model (LLM) exclusively for grammar and language polishing. All technical content, scientific claims, and experimental results were conceived, derived, and verified solely by the authors.

\end{document}